\documentclass{article}

\usepackage{iclr2027_conference,times}

\usepackage[utf8]{inputenc}
\usepackage[T1]{fontenc}
\usepackage{amsmath}
\usepackage{amsfonts}
\usepackage{booktabs}
\usepackage{nicefrac}
\usepackage{microtype}
\usepackage{xcolor}
\usepackage{graphicx}
\usepackage{caption}
\usepackage{float}
\usepackage{multirow}
\usepackage{makecell}
\usepackage{comment}
\usepackage{indentfirst}
\usepackage{wrapfig}
\usepackage{url}
\usepackage{hyperref}
\usepackage{nameref}

\hypersetup{
  colorlinks=true,
  linkcolor=blue,
  citecolor=blue,
  urlcolor=blue,
  pdfborder={0 0 0}
}

\newcommand{\appcontentsline}[1]{%
  \par\noindent
  \hyperref[#1]{%
    \textcolor{blue}{%
      \textbf{\makebox[2.2em][l]{\ref*{#1}}\nameref*{#1}}%
    }%
  }%
  \par
}

\newcommand{\appsubcontentsline}[1]{%
  \par\noindent\hspace{1.8em}
  \hyperref[#1]{%
    \textcolor{blue}{%
      \makebox[3.2em][l]{\ref*{#1}}\nameref*{#1}%
    }%
  }%
  \par
}

\newcommand{\appsubsubcontentsline}[1]{%
  \par\noindent\hspace{3.6em}
  \hyperref[#1]{%
    \textcolor{blue}{%
      \makebox[4.2em][l]{\ref*{#1}}\nameref*{#1}%
    }%
  }%
  \par
}

\graphicspath{{nips_src/}{nips_src/sec/}}

\title{DyCoPart: Dynamic Body-Part Coordination for Text-to-Motion Generation}

\newcommand{\affmark}[1]{\raisebox{.55ex}{\normalfont\fontsize{7}{7}\selectfont #1}}
\author{%
  \parbox[t]{\dimexpr\textwidth-2\tabcolsep\relax}{%
    \centering\bfseries
    Xingzu Zhan\affmark{1}\quad Honghang Chen\affmark{2,3}\quad
    Chen Xie\affmark{1}\quad Qifeng Chen\affmark{4}\\
    Genpei Zhang\affmark{5}\quad Wenbo Wang\affmark{1}\quad
    Xiaochun Mai\affmark{1,*}\\[3pt]
    \normalfont\small
    \affmark{1}Shenzhen University\qquad
    \affmark{2}ShanghaiTech University\\
    \affmark{3}Institute of Computing Technology, Chinese Academy of Sciences\\
    \affmark{4}The Ohio State University\qquad
    \affmark{5}University of Wisconsin--Madison\\[1pt]
    \affmark{*}Corresponding author%
  }%
}

\iclrfinalcopy
\ificlrfinal
  \colorlet{blue}{black}
  \hypersetup{
    hidelinks,
    pdftitle={DyCoPart: Dynamic Body-Part Coordination for Text-to-Motion Generation},
    pdfauthor={Xingzu Zhan, Honghang Chen, Chen Xie, Qifeng Chen, Genpei Zhang, Wenbo Wang, Xiaochun Mai}
  }
\fi

\begin{document}

\maketitle

\begin{figure}[H]
  \centering
  \captionsetup{font=small}
  \includegraphics[width=0.95\linewidth]{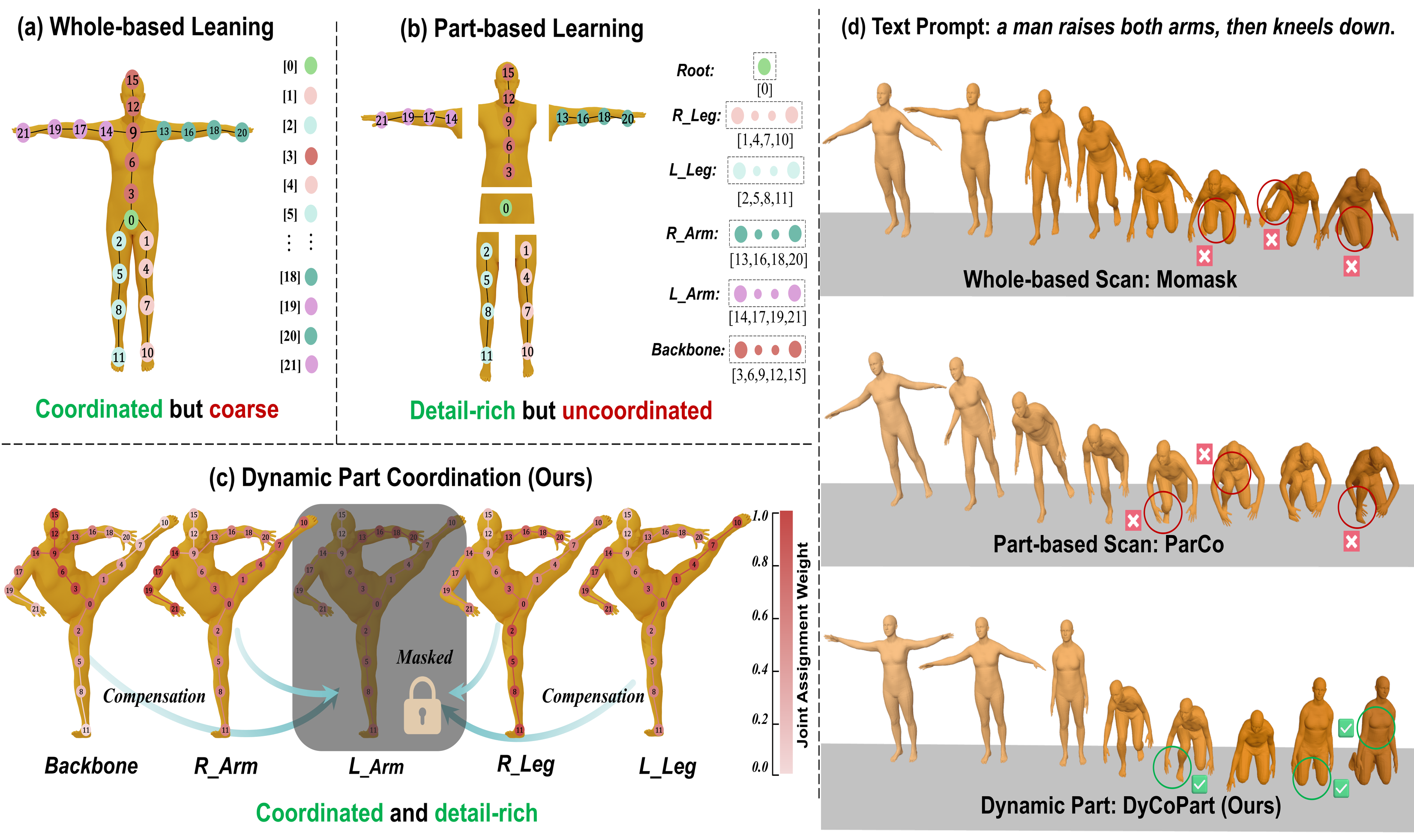}
  \vspace{-4mm}
  \caption{
 Motivations of DyCoPart.
(a) Full-body modeling maintains global coordination but tends to generate coarse local motions.
(b) Static part-wise modeling captures fine-grained details but can break whole-body coordination {\color{blue}in the evaluated fixed-part variant}.
(c) DyCoPart dynamically routes joints into motion-adaptive parts, where darker colors indicate larger routing weights of joints to this dynamic part, and further applies {\color{blue}conditional, gated previous-frame coordination among part slots}.
(d) Qualitative results show that our method produces more coherent and physically plausible motions.  }
  \label{fig:introduction}
\end{figure}

\begin{abstract}

Text-to-motion (T2M) generation aims to synthesize realistic and physically plausible human motion sequences that are semantically consistent with natural-language descriptions. 
Despite substantial progress, existing T2M methods still face two key limitations: holistic models tend to miss fine-grained local articulations, while fixed part-based models struggle to capture motion-dependent body coordination due to predefined body-part partitions. 
To address these limitations, we propose \textbf{DyCoPart}, a dynamic coordinated part-aware framework for text-to-motion generation. 
DyCoPart first encodes joint-level kinematic dependencies with a lightweight graph module and softly routes joints into six dynamic parts under anatomical-prior guidance, producing part tokens that capture both fine-grained local dynamics and motion-dependent coordination. These part tokens are then processed by a shared spatial Part State Space Model, through which whole-body spatial structure is further modeled in the dynamic-part space. 
Based on the coordinated part representations, a directed causal coordination rectifier is introduced, where temporally causal cross-part messages are propagated among dynamic-part slots so that whole-body coherence can be recovered from corrupted or misaligned local dynamics.
Experiments on HumanML3D and KIT-ML demonstrate strong quantitative performance, and coherence-level
evaluations further show that DyCoPart generates more fine-grained, physically plausible, and globally coordinated whole-body motions.
Our open-source code is available at {\urlstyle{same}\url{https://chorl0229.github.io/DyCoPart-Page/}}.

\end{abstract}

\section{Introduction}
\label{sec:introduction}

Text-to-motion aims to generate realistic human motion sequences that are semantically consistent with natural-language descriptions. However, this task poses significant challenges, requiring a model to simultaneously account for intricate spatial-temporal dynamics, fine-grained body-part coordination, and physical plausibility constraints, while remaining faithful to rich semantic descriptions.

{\color{blue}Recent studies have increasingly explored part-aware motion modeling to improve fine-grained articulation and inter-part coordination. For example, ParCo~\cite{zou2024parco} introduces communication among multiple part-specific generators, while LGTM~\cite{sun2024lgtm} employs an attention-based full-body optimizer to integrate independently generated local motions. AttT2M~\cite{zhong2023attt2m} and HiSTF Mamba~\cite{zhan2025histf} further explore body-part modeling and the fusion of local and global motion representations. These approaches demonstrate that cross-part information exchange and global coordination have already been investigated in text-to-motion generation. Nevertheless, there remains room to further explore how inter-part information flow can adapt to evolving motion states. In particular, predefined semantic part representations do not explicitly provide motion-conditioned joint-to-part reassignment, while existing coordination and fusion mechanisms differ in how they model temporally directed dependencies between historical and current part states. Consequently, maintaining adaptive and asymmetric coordination when local part dynamics become unreliable remains a challenging problem, especially for complex actions involving strong inter-part coupling.}

To address these limitations and jointly capture fine-grained local articulation and coordinated whole-body dynamics, we propose DyCoPart, a dynamic coordinated part-aware framework for text-to-motion generation. As illustrated in Fig.~\ref{fig:introduction} (c), DyCoPart replaces fixed anatomical body parts with motion-adaptive Dynamic Parts, allowing each part representation to focus on action relevant joints while maintaining motion coordination. These dynamic-part tokens preserve fine-grained local articulation and provide a flexible representation space for modeling coordination among different body regions. The Spatial Part State Space Model further refines these tokens by capturing structured dependencies across Dynamic Parts, so that local details and whole body organization can be jointly represented. To improve temporal consistency, the directed causal coordination rectifier uses historical part states to provide corrective context for current part representations, helping the model recover from unreliable or inconsistent local dynamics. During training, counterfactual part perturbations encourage the remaining reliable parts to produce compensatory responses, which strengthens coordination robustness and leads to more coherent full body motion generation. As shown in of Fig.~\ref{fig:introduction} (d), DyCoPart jointly improves spatial flexibility, temporal dependency modeling, and coordination robustness, leading to motions that are more semantically accurate, globally coherent, and physically plausible.

Our contributions are summarized as follows.

\begin{itemize}
    \item We propose Dynamic Part Learning, a motion-adaptive dynamic-part representation module. Controlled ablations show that it improves local motion quality while mitigating the coordination degradation observed with fixed-part modeling.

    \item We introduce a Directed Causal Coordination Rectifier to explicitly model temporal causal dependencies among body parts and correct locally unreliable or uncoordinated dynamics through reliable part-level context.

    \item We validate DyCoPart on two standard benchmarks, HumanML3D and KIT-ML, where it achieves strong performance on widely used text-to-motion evaluation metrics.

    \item We propose an evaluation protocol for limb-level detail and whole-body coordination, under which DyCoPart achieves the best results and demonstrates stronger local expressiveness and global coordination quality.
\end{itemize}

\vspace{-1mm}
\section{Related Work}

\vspace{-0.5mm}
\subsection{Whole-body text-to-motion generation}
Whole-body methods generate a complete motion sequence directly from a textual description. Early studies progressed from direct language-to-pose mapping~\cite{ahuja2019language2pose} to benchmark-driven full-body motion generation~\cite{guo2022generating}, with later works improving holistic motion representations through variational latent spaces~\cite{petrovich2022temos}, CLIP-aligned embeddings~\cite{tevet2022motionclip}, temporal action composition~\cite{athanasiou2022teach}, and reciprocal motion-text tokenization~\cite{guo2022tm2t}.
Recent progress is mainly driven by diffusion-based and discrete-token modeling. Diffusion-based methods~\cite{tevet2022human,chen2023executing,zhang2024motiondiffuse,zhang2023remodiffuse,zhan2026t2m,zhang2024motion} enhance realism, diversity, and sampling quality by denoising either motion sequences or latent representations.
Discrete-token methods~\cite{zhang2023generating,ribeiro2024motiongpt,guo2024momask} formulate motion as quantized tokens and employ autoregressive, language-model, or masked prediction objectives for text-conditioned generation.
Further extensions~\cite{zhang2023finemogen,chi2024m2d2m,barquero2024seamless,dai2024motionlcm} explore long-motion composition, multi-motion generation, and fast controllable sampling.
These methods serve as the main whole-body baselines and offer strong global sequence modeling for text-to-motion generation. However, their holistic representations often overlook fine local articulations and localized motion semantics, limiting detailed limb modeling.

\vspace{-2mm}
\subsection{Part-based text-to-motion generation}
Part-based methods explicitly decompose motion representations according to semantic body regions, aiming to improve fine-grained limb generation. Early studies explored coarse upper- and lower-body decomposition, body-part attention, and fine-grained text-motion alignment to better handle compositional actions and localized motion semantics~\cite{ghosh2021synthesis,zhong2023attt2m,wang2023fg}.

Recent works further move from coarse body decomposition to finer part-aware modeling. Along this line, existing methods strengthen part-level generation through LLM-refined body-part descriptions, fine-grained diffusion, part-specific narratives, independent part generators, discrete part codebooks, and part-guided fusion mechanisms~\cite{shi2024fg,sun2024lgtm,zou2024parco,hong2026bipo,zhan2025histf,heo2026party}. 
These methods form the main part-based baselines for text-to-motion generation. {\color{blue}Compared with holistic methods, part-aware approaches provide more explicit representations for localized articulations. Importantly, recent methods have also explored cross-part communication and local-to-global fusion to improve whole-body coordination. However, these methods adopt different strategies for coordinating part representations, leaving further opportunities to investigate motion-adaptive joint assignments and temporally directed, condition-aware information propagation across parts.}

{\color{blue}Skeleton-aware and part-guided methods provide closely related alternatives. MoGenTS~\cite{yuan2024mogents} quantizes individual joints and models their spatial--temporal structure; SALAD~\cite{hong2025salad} uses skeleton-aware latent diffusion, while Light-T2M~\cite{zeng2025light} combines local information modeling with Mamba-based processing. ParTY~\cite{heo2026party} uses predefined arm and leg streams, autoregressive part-guided holistic generation, and Holistic-Part Fusion. DyCoPart instead learns frame-dependent joint-to-part assignments and applies conditional, gated previous-frame messages within a full-sequence diffusion denoiser. These distinctions motivate the matched routing and temporal-connection controls, rather than implying that competing methods cannot model coordination.}

\vspace{-1mm}
\section{Method}
\label{method}
\vspace{-0.5mm}
\subsection{Overview of DyCoPart}
\begin{figure}[t]
  \centering
  \includegraphics[width=0.93\linewidth]{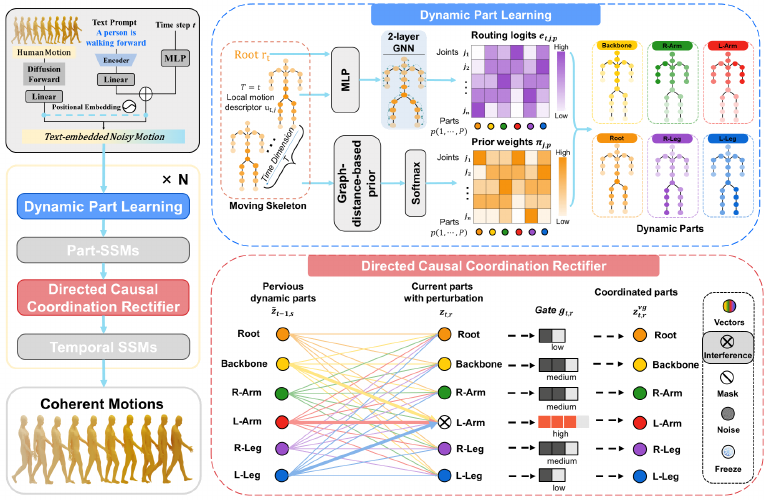}
\vspace{-1.5mm}
\caption{\textcolor{blue}{\textbf{Overview of the proposed DyCoPart framework.} Given a text prompt and diffusion timestep, DyCoPart processes text-conditioned noisy motion through stacked layers comprising Dynamic Part Learning, Part-SSMs, DCCR, and Temporal SSMs. Dynamic Part Learning adaptively assigns joints to six semantically anchored part slots. DCCR establishes directed information flow from previous-frame source parts to current-frame target parts, with condition-aware edge weights and target-specific gates. Training-only perturbations (masking, freezing, and noise injection) improve coordination robustness. The resulting part representations are fused to generate coherent full-body motions.}}

  \label{fig:DyCoPart}
  \vspace{-4.5mm}
\end{figure}

To address the issues of (1) insufficient modeling of fine grained local articulation dynamics and (2) weak coordination among body parts in whole body motion, we propose DyCoPart, as shown in Fig.~\ref{fig:DyCoPart}, a dynamic coordinated
part-aware framework for text-to-motion generation. DyCoPart first learns
motion-aware joint dependencies with a Graph Neural Network (GNN) and dynamically routes joints into six
semantic Dynamic-Parts under anatomical-prior guidance. Each dynamic-Parts is softly initilized according to the current motion state and skeletal context, enabling the part
tokens to capture both fine-grained local dynamics and motion-dependent coordination.
{\color{blue}A shared part-wise Part-SSM scans the latent-feature axis independently for each part. DCCR then exchanges conditional, gated messages from previous-frame part tokens. The refined part features are mapped back to joints and fused with the whole-body pathway before a Temporal-SSM processes motion time. The temporal lag specifies the sources of cross-part messages within an offline full-sequence denoiser; it does not make the complete model temporally causal.}

\vspace{-0.5mm}
\subsection{Dynamic Part Learning}
Our goal is to learn six semantically meaningful yet motion-adaptive body parts that capture both global coordination and fine-grained local dynamics. Instead of using a fixed hard partition of joints, we predefine six coarse dynamic-part slots
\begin{equation}
\mathcal{P}=\{\text{Root},\text{R\_Leg},\text{L\_Leg},\text{Backbone},\text{R\_Arm},\text{L\_Arm}\},
\end{equation}
and softly route each joint to these slots according to its state of motion and skeletal context. Specifically, we first encode non-root joints with local motion cues and propagate information over the skeleton graph to obtain motion-aware joint features. We then predict motion-conditioned joint-to-part routing scores under an anatomical prior, enabling adaptive yet semantically consistent assignments. Finally, the routed joint features are aggregated into dynamic-part tokens and processed by a {\color{blue}shared part-wise feature-axis Part-SSM}, producing part representations that encode both local articulation details and coordinated whole body semantics.

\textbf{Kinematic relation learning.}
Given a motion sequence $\mathbf{X}\in\mathbb{R}^{B\times T\times D}$, where $B$, $T$, and $D$ denote the batch size, sequence length, and motion dimension, we construct a local descriptor $\mathbf{u}_{t,j}$ for each non root joint from its relative position, rotation, and local velocity. The root state $\mathbf{r}_t$ serves as a global reference to ensure consistent joint encoding. We then project the descriptor into the latent space and inject the root context into each joint feature:
\begin{equation}
\mathbf{h}_{t,j}^{(0)}
=
\mathrm{GELU}
\left(
\mathbf{W}_2
\,
\mathrm{GELU}
\left(
\mathbf{W}_1 \mathbf{u}_{t,j}
\right)
\right)
+
\mathrm{GELU}
\left(
\mathbf{W}_r \mathbf{r}_t
\right).
\end{equation}
where $\mathbf{W}_1\in\mathbb{R}^{d_G\times d_u}$ and $\mathbf{W}_2\in\mathbb{R}^{d_G\times d_G}$ are learnable projection matrices for the local joint descriptor, and $\mathbf{W}_r\in\mathbb{R}^{d_G\times d_r}$ projects the root state into the same graph latent space. We then propagate information along the skeleton graph using a two-layer graph convolution to encode kinematic dependencies among joints. Let $\hat{\mathbf{A}}$ denote the normalized adjacency matrix of the skeleton graph and let $J_{\mathrm{nr}}$ denote the number of non-root joints. The $\ell$-th propagation layer is defined as
\begin{equation}
\mathbf{h}_{t,j}^{(\ell+1)}
=
\mathrm{GELU}
\left(
\mathbf{W}_{\mathrm{self}}^{(\ell)}\mathbf{h}_{t,j}^{(\ell)}
+
\mathbf{W}_{\mathrm{nbr}}^{(\ell)}
\sum_{i=1}^{J_{\mathrm{nr}}}
\hat{\mathbf{A}}_{ji}\mathbf{h}_{t,i}^{(\ell)}
\right),
\quad \ell\in\{0,1\}.
\end{equation}
where $\mathbf{W}_{\mathrm{self}}^{(\ell)}\in\mathbb{R}^{d_G\times d_G}$ and $\mathbf{W}_{\mathrm{nbr}}^{(\ell)}\in\mathbb{R}^{d_G\times d_G}$ are learnable transformations for the self feature and the aggregated neighboring feature, respectively. After propagation, we obtain the joint representation $\mathbf{h}_{t,j}=\mathbf{h}_{t,j}^{(2)}$, which integrates local motion cues, global root context, and skeletal topology. Based on this feature, we predict motion-conditioned routing logits as
\begin{equation}
\mathbf{e}_{t,j}
=
\mathbf{W}_a\mathbf{h}_{t,j}+\mathbf{d}
=
\left[
e_{t,j,1}, e_{t,j,2}, \ldots, e_{t,j,P}
\right]^\top
\in \mathbb{R}^{P},
\end{equation}
where $\mathbf{W}_a\in\mathbb{R}^{P\times d_G}$ is the learnable routing projection and $\mathbf{d}\in\mathbb{R}^{P}$ is a learnable bias vector. Each element $e_{t,j,p}$ denotes the routing score of joint $j$ to part slot $p$ at time step $t$.

Equivalently, the score for assigning joint $j$ to part $p$ is
\begin{equation}
e_{t,j,p}
=
\mathbf{w}_{a,p}^{\top}\mathbf{h}_{t,j}
+
d_p,
\end{equation}
where $\mathbf{w}_{a,p}^{\top}$ is the $p$-th row of $\mathbf{W}_a$ and $d_p$ is the $p$-th element of $\mathbf{d}$. These routing logits already reflect motion patterns and joint dependencies, but by themselves do not guarantee anatomically meaningful part assignments.

\textbf{Anatomical-prior-guided dynamic routing.}
To make the learned part assignments semantically consistent while still preserving cross-part coordination, we introduce an anatomical prior over parts. For each part $p\in\mathcal{P}$, we define an anchor set $\mathcal{A}_p$ on the kinematic graph $\mathcal{G}=(\mathcal{V},\mathcal{E})$. The prior logit and its normalized prior weight are defined as
\begin{equation}
\left\{
\begin{aligned}
b_{j,p} &= -\alpha\, d_{\mathcal{G}}(j,\mathcal{A}_p)+c_p+\Delta b_{j,p},\\[2pt]
\pi_{j,p} &=
\frac{\exp(b_{j,p})}
{\sum\limits_{p'\in\mathcal{P}}\exp(b_{j,p'})},
\end{aligned}
\right.
\qquad p\in\mathcal{P}.
\end{equation}
Here, $\alpha>0$ controls how quickly the prior decays as joint $j$ moves farther away from the anchor set $\mathcal{A}_p$. $c_p$ is a part-specific bias, and $\Delta b_{j,p}$ is a learnable residual term that allows moderate adaptation to different datasets and motion patterns. In this way, each joint is encouraged to favor its anatomically matched part, while the softmax normalization still preserves nonzero probability mass on other parts, which helps maintain cross-part coordination. We then combine the motion-conditioned routing logits with the anatomical prior to obtain the final joint-to-part assignment weights:
\begin{equation}
m_{t,j,p}
=
\frac{\pi_{j,p}\exp(e_{t,j,p})}
{\sum\limits_{p'\in\mathcal{P}}\pi_{j,p'}\exp(e_{t,j,p'})},
\qquad p\in\mathcal{P}.
\end{equation}
The weight $m_{t,j,p}$ measures how much joint $j$ contributes to part $p$ at time step $t$.

{\color{blue}\textbf{Dynamic-part modeling and scan axis.}
The assignment weights aggregate joint features into part tokens. After projection to $D_p=128$, diffusion-step-token insertion, and dynamic convolution, let $F_p\in\mathbb{R}^{(T+1)\times D_p}$ denote the representation of part $p$ immediately before the SSM. The operation is
\begin{equation}
\begin{aligned}
\mathbf{z}_{t,p}&=\sum_{j=1}^{J_{\mathrm{nr}}}m_{t,j,p}\mathbf{h}_{t,j},\\
\widetilde F_p&=\left[\mathrm{SSM}_{d:1\rightarrow D_p}(F_p^\top)\right]^\top.
\end{aligned}
\label{eq:part_feature_scan}
\end{equation}
The six slots are folded into the batch dimension and share SSM parameters. The SSM input is $[BS,D_p,T+1]$, with $S=6$, or $[6B,128,197]$ for 196 frames. The unidirectional scan follows latent-feature positions $1$ through $128$, rather than part indices or motion frames. Removing the diffusion-step token yields the frame-indexed part features $\tilde{\mathbf z}_{t,p}$. Explicit cross-part communication is performed by DCCR; the later Temporal-SSM scans motion time.
}

\subsection{Directed Causal Coordination Rectifier}

{\color{blue}DCCR refines the six dynamic-part tokens through directed, conditional cross-part attention and gated vector messages. Its purpose is to improve coordination when local part features are unreliable. The term ``causal in its name refers only to previous-frame source indexing; it does not denote identified physical causation or a causal full-sequence denoiser.}

For simplicity, let $\mathbf{z}_{t,s}\in\mathbb{R}^{d_z}$ denote the Part-SSM-enhanced token
of part $s$ at time step $t$, where $s\in\{1,\ldots,S\}$ and $S=6$. We treat each part token
as a graph node, with a directed edge $s\!\to\! r$ encoding the influence from source part $s$
to target part $r$. {\color{blue}To provide historical context, each source node is constructed from the}
previous slot state, i.e., $\bar{\mathbf{z}}_{t,s}=\mathbf{z}_{t-1,s}$ for $t>1$, with the
{\color{blue}first frame used as initialization}, while target nodes remain in the current slot state. The
resulting directed graph models how historical part states provide corrective context for
current inter-part coordination.

\textbf{Efficient factorized directed-edge scoring.}
A direct way to compute directed edge scores is to build pairwise features for all ordered slot pairs $(s,r)$ and feed them into an MLP. However, this requires expanding source, target, condition, and phase features over all pairs, causing unnecessary memory and computation. We instead adopt a factorized query key scorer, which computes slot projections once and forms pairwise logits through lightweight dot products with condition and phase modulations, while preserving pair specific directed interactions. Specifically, for each ordered edge $s\rightarrow r$, we compute the directed compatibility logit as

\begin{equation}
e_{t,s,r}
=
\frac{
q(\bar{\mathbf{z}}_{t,s})^{\top}
k(\mathbf{z}_{t,r})
}{
\sqrt{d_z}
}
+
\Psi_c(\mathbf{c}_t)_{s,r}
+
\Psi_p(\mathbf{p}_t)_{s,r}
.
\end{equation}
Here, $q(\cdot)$ and $k(\cdot)$ are linear projections for source and target slots, respectively. The first term measures the content-dependent compatibility between the previous source part and the current target part. The vector $\mathbf{c}_t$ denotes the whole-body condition extracted from the whole-motion branch, and $\Psi_c(\cdot)$ maps it to an $S\times S$ edge-wise modulation matrix. The vector $\mathbf{p}_t$ is a motion phase representation encoded from the root state and foot-contact features, and $\Psi_p(\cdot)$ provides phase-aware edge modulation. To avoid a trivial identity path, self-loops are masked before normalization:
\begin{equation}
\hat{e}_{t,s,r}
=
\begin{cases}
e_{t,s,r}, & s\neq r,\\
-\infty, & s=r.
\end{cases}
\end{equation}
We then apply a standard softmax over the source dimension for each target node:
\begin{equation}
A_{t,s,r}
=
\frac{
\exp(\hat{e}_{t,s,r})
}{
\sum\limits_{s'=1}^{S}
\exp(\hat{e}_{t,s',r})
},
\qquad
\sum_{s=1}^{S} A_{t,s,r}=1.
\end{equation}
The resulting matrix $\mathbf{A}_t\in\mathbb{R}^{S\times S}$ is a directed incoming coordination graph, where $A_{t,s,r}$ measures how much the previous state of source part $s$ contributes to the current update of target part $r$.

\textbf{Vector-valued directed message passing.}
Unlike a scalar relation graph that only estimates edge strengths, our graph propagates vector-valued messages along directed edges. Each source slot first generates a value vector through a message projection $v(\cdot)$. The incoming message for target part $r$ is then obtained by aggregating all directed source messages:
\begin{equation}
\mathbf{m}_{t,r}
=
\sum_{s=1}^{S}
A_{t,s,r}
\,
v(\bar{\mathbf{z}}_{t,s}).
\end{equation}
This message contains coordinated motion information delivered from other parts to the target part. Since the edge weight $A_{t,s,r}$ is directional and normalized for each target, the graph can represent asymmetric dependencies such as legs driving the root or the root stabilizing arms, rather than forcing all inter-part relations to be symmetric. To adaptively control the strength of graph-based coordination, we introduce a target-specific gate conditioned on target slot, whole-body state, and the motion phase:
\begin{equation}
g_{t,r}
=
\sigma
\left(
\phi_z(\mathbf{z}_{t,r})
+
\phi_c(\mathbf{c}_t)
+
\phi_p(\mathbf{p}_t)
\right),
\end{equation}
where $\phi_z$, $\phi_c$, and $\phi_p$ are lightweight linear projections and $\sigma(\cdot)$ denotes the sigmoid function. The gate is further enhanced at motion event frames, such as foot-contact transitions. Let $\epsilon_t\in\{0,1\}$ denote the event indicator and let $\eta$ be a learnable event gain. The final graph update is defined as
\begin{equation}
\mathbf{z}^{\mathrm{vg}}_{t,r}
=
\mathrm{LN}
\left(
\mathbf{z}_{t,r}
+
(1+\eta\epsilon_t)
g_{t,r}
\mathbf{m}_{t,r}
\right).
\end{equation}
Here, $\mathrm{LN}(\cdot)$ denotes layer normalization. The residual connection preserves the target representation, while the gated directed message injects cross-part coordination only when it useful. Thus, the graph refines each dynamic-part token using {\color{blue}previous-frame, direction-aware vector messages}.

{\color{blue}\textbf{Interpretation of the coordination mechanism.}
The components of DCCR play complementary roles in cross-part coordination. Specifically, the directed adjacency weight $A_{t,s,r}$ determines the relative contribution of each historical source part $s$ to the current target part $r$, while the target-specific gate $g_{t,r}$ controls the overall strength of the aggregated message injected into that target. Thus, edge weights operate at the source-target pair level, whereas the gate operates at the target-part level. In addition, the event indicator $\epsilon_t$ adaptively enhances message injection around motion transitions, such as foot-contact changes. The residual connection preserves the original target representation while incorporating complementary information from other parts.

During training, we further introduce three types of counterfactual perturbations to simulate unreliable local dynamics. Masking removes selected part information, freezing prevents selected part representations from evolving temporally, and noise injection adds perturbations to selected part features. These operations encourage the rectifier to exploit information from the remaining parts to maintain coherent motion. Importantly, all three perturbations are training-only operations and are disabled during standard inference.
}

{\color{blue}\textbf{Conditions at each denoising evaluation.}
At evaluation $k$, the whole-body condition $\mathbf c_t^{(k)}$ is the frame-aligned hidden output of the whole-body pathway within the current backbone block, with the diffusion-step token removed. A learned readout of the current block's hidden representation supplies seven root and four contact channels. These are internal feature proxies, not raw channels of $x^{(k)}$ or the final clean-motion prediction from the complete forward pass. Two temporal convolutions (kernel size 3, padding 1), with GELU between them, encode their concatenation into a 32-dimensional feature $\mathbf p_t^{(k)}$. This is a learned root/contact embedding, not an explicitly estimated periodic angle. The event indicator detects adjacent-frame changes in the contact proxies thresholded at 0.5 and expands each transition to its immediate neighboring frames. All conditions are recomputed at every denoiser evaluation and for both classifier-free guidance branches, without ground-truth motion, phase, or contact annotations. Figure~\ref{fig:DyCoPart} identifies the whole-body pathway; noise-level diagnostics are provided in Appendix~\ref{app:conditioning_diagnostics}.

\textbf{Mapping parts back to joints.}
Each DCCR-refined token is projected to a 64-dimensional feature $\mathbf r_{t,p}$. The current block's assignments are reused to reconstruct non-root joint features:
\begin{equation}
\widehat{\mathbf h}_{t,j}=\sum_{p=1}^{6}m_{t,j,p}\mathbf r_{t,p},\qquad
\widehat{\mathbf q}_{t,j}=W_{\mathrm{dec}}\widehat{\mathbf h}_{t,j}+b_{\mathrm{dec}}.
\label{eq:part_to_joint}
\end{equation}
The shared affine decoder maps 64 features to the 12-dimensional position, rotation, and velocity descriptor. Root and foot-contact channels are assembled separately. The motion-format representation is projected to the backbone width and fused with the whole-body pathway.

\textbf{Training perturbations and active objective.}
We apply a random part intervention with probability 0.1, selecting masking, freezing, or noise injection uniformly conditional on intervention. Reference and perturbed forward passes define response, compensation, and output-stability losses. The active objective on HumanML3D and KIT-ML is
\begin{equation}
\mathcal L=3\mathcal L_{\mathrm{denoise}}+0.3I
\left(\mathcal L_{\mathrm{resp}}+\mathcal L_{\mathrm{comp}}+\mathcal L_{\mathrm{stab}}\right),
\quad I\sim\mathrm{Bernoulli}(0.1).
\label{eq:active_objective}
\end{equation}
Thus, each auxiliary loss has weight 0.3 when an intervention is applied. The response and compensation margins are 0.15 and 0.05, respectively. Compensation encourages other slots to respond, while output stability constrains the prediction; compensation alone does not prescribe a corrective direction. These are training losses, distinct from adjacency penalties. Temporal-variation, incoming-entropy, and reciprocal-edge regularizers were not enabled in the reported experiments. Appendix~\ref{app:coord_reg} gives the exact active losses.
}

\vspace{-1.5mm}

\section{Experiments}

\label{experiments}

\begin{table*}[!ht]
\captionsetup{font=small}
\nocite{tevet2022human,zhang2024motiondiffuse,chen2023executing,zhan2026t2m,zhang2023generating,guo2024momask,pinyoanuntapong2024mmm,zhong2023attt2m,zou2024parco}
\caption{Comparison of results on the HumanML3D and KIT-ML test sets. The right arrow ($\rightarrow$) indicates that values closer to real motions correspond to better performance. Each evaluation was run 20 times, and ``$\pm$'' denotes the 95\% confidence interval. Bold text highlights the best scores, while underlined entries mark the second-best scores.}
\label{tab:main_benchmarks}
\centering
\small
\vspace{-1.5mm}
\resizebox{0.94\textwidth}{!}{%
  \begin{tabular}{l@{\hspace{0.35cm}}ccccccc}
    \toprule
    \multirow{2}{*}{\hspace{10mm}Methods} & \multicolumn{3}{c}{R Precision$\uparrow$} & \multirow{2}{*}{FID$\downarrow$} & \multirow{2}{*}{MM Dist$\downarrow$} & \multirow{2}{*}{Diversity$\rightarrow$} & \multirow{2}{*}{MModality$\uparrow$} \\
    \cmidrule(lr){2-4}
    & Top 1 & Top 2 & Top 3 & & & & \\
    \midrule
    \hspace{7mm}\textit{On the HumanML3D} & \textit{0.511}$^{\pm .003}$ & \textit{0.703}$^{\pm .003}$ & \textit{0.797}$^{\pm .002}$ & \textit{0.002}$^{\pm .000}$ & \textit{2.974}$^{\pm .008}$ & \textit{9.503}$^{\pm .065}$ & -- \\
    \midrule
    \hyperlink{cite.tevet2022human}{MDM} & 0.320$^{\pm .005}$ & 0.498$^{\pm .004}$ & 0.611$^{\pm .007}$ & 0.544$^{\pm .044}$ & 5.566$^{\pm .027}$ & \underline{9.559}$^{\pm .086}$ & \textbf{2.799}$^{\pm .072}$ \\
    \hyperlink{cite.zhang2024motiondiffuse}{MotionDiffuse} & 0.491$^{\pm .001}$ & 0.681$^{\pm .001}$ & 0.782$^{\pm .001}$ & 0.630$^{\pm .001}$ & 3.113$^{\pm .001}$ & 9.410$^{\pm .049}$ & 1.553$^{\pm .042}$ \\
    \hyperlink{cite.chen2023executing}{MLD} & 0.481$^{\pm .003}$ & 0.673$^{\pm .003}$ & 0.772$^{\pm .002}$ & 0.473$^{\pm .013}$ & 3.196$^{\pm .010}$ & 9.724$^{\pm .082}$ & 2.413$^{\pm .079}$ \\
    \hyperlink{cite.zhan2026t2m}{T2M Mamba} & 0.506$^{\pm .002}$ & 0.696$^{\pm .002}$ & 0.793$^{\pm .002}$ & 0.068$^{\pm .004}$ & 3.034$^{\pm .007}$ & \textbf{9.497}$^{\pm .010}$ & 2.310$^{\pm .065}$ \\
    \hyperlink{cite.zhang2023generating}{T2M-GPT} & 0.492$^{\pm .003}$ & 0.679$^{\pm .002}$ & 0.775$^{\pm .002}$ & 0.141$^{\pm .005}$ & 3.121$^{\pm .009}$ & 9.722$^{\pm .082}$ & 1.831$^{\pm .048}$ \\
    \hyperlink{cite.guo2024momask}{MoMask} & \underline{0.521}$^{\pm .002}$ & \underline{0.713}$^{\pm .002}$ & \underline{0.807}$^{\pm .002}$ & \underline{0.045}$^{\pm .002}$ & 2.958$^{\pm .008}$ & -- & 1.241$^{\pm .040}$ \\
    \hyperlink{cite.pinyoanuntapong2024mmm}{MMM} & 0.504$^{\pm .003}$ & 0.696$^{\pm .003}$ & 0.794$^{\pm .002}$ & 0.080$^{\pm .003}$ & 2.998$^{\pm .007}$ & 9.411$^{\pm .058}$ & 1.164$^{\pm .041}$ \\
    \hyperlink{cite.zhong2023attt2m}{AttT2M} & 0.499$^{\pm .003}$ & 0.690$^{\pm .002}$ & 0.786$^{\pm .002}$ & 0.112$^{\pm .006}$ & 3.038$^{\pm .007}$ & 9.700$^{\pm .090}$ & 2.452$^{\pm .051}$ \\
    \hyperlink{cite.zou2024parco}{ParCo} & 0.515$^{\pm .003}$ & 0.706$^{\pm .003}$ & 0.801$^{\pm .002}$ & 0.109$^{\pm .005}$ & \underline{2.927}$^{\pm .008}$ & 9.576$^{\pm .088}$ & 1.382$^{\pm .060}$ \\
    \midrule
    DyCoPart (Ours) & \textbf{0.565}$^{\pm .002}$ & \textbf{0.761}$^{\pm .002}$ & \textbf{0.848}$^{\pm .002}$ & \textbf{0.041}$^{\pm .001}$ & \textbf{2.682}$^{\pm .006}$ & 9.661$^{\pm .078}$ & \underline{2.529}$^{\pm .044}$ \\
    \midrule
    \hspace{9mm}\textit{On the KIT-ML} & \textit{0.424}$^{\pm .005}$ & \textit{0.649}$^{\pm .006}$ & \textit{0.779}$^{\pm .006}$ & \textit{0.031}$^{\pm .004}$ & \textit{2.788}$^{\pm .012}$ & \textit{11.08}$^{\pm .097}$ & -- \\
    \midrule
    \hyperlink{cite.tevet2022human}{MDM} & 0.164$^{\pm .004}$ & 0.291$^{\pm .004}$ & 0.396$^{\pm .004}$ & 0.497$^{\pm .021}$ & 9.191$^{\pm .022}$ & 10.85$^{\pm .109}$ & 1.907$^{\pm .214}$ \\
    \hyperlink{cite.zhang2024motiondiffuse}{MotionDiffuse} & 0.417$^{\pm .004}$ & 0.621$^{\pm .004}$ & 0.739$^{\pm .004}$ & 1.954$^{\pm .062}$ & 2.958$^{\pm .005}$ & \underline{11.10}$^{\pm .143}$ & 0.730$^{\pm .013}$ \\
    \hyperlink{cite.chen2023executing}{MLD} & 0.390$^{\pm .008}$ & 0.609$^{\pm .008}$ & 0.734$^{\pm .007}$ & 0.404$^{\pm .027}$ & 3.204$^{\pm .027}$ & 10.80$^{\pm .117}$ & \underline{2.192}$^{\pm .071}$ \\
    \hyperlink{cite.zhan2026t2m}{T2M Mamba} & \underline{0.437}$^{\pm .006}$ & \underline{0.659}$^{\pm .006}$ & \underline{0.784}$^{\pm .006}$ & \underline{0.195}$^{\pm .021}$ & \underline{2.756}$^{\pm .018}$ & 10.92$^{\pm .096}$ & 1.512$^{\pm .088}$ \\
    \hyperlink{cite.zhang2023generating}{T2M-GPT} & 0.416$^{\pm .006}$ & 0.627$^{\pm .006}$ & 0.745$^{\pm .006}$ & 0.514$^{\pm .029}$ & 3.007$^{\pm .023}$ & 10.921$^{\pm .108}$ & 1.570$^{\pm .039}$ \\
    \hyperlink{cite.guo2024momask}{MoMask} & 0.433$^{\pm .007}$ & 0.656$^{\pm .005}$ & 0.781$^{\pm .005}$ & 0.204$^{\pm .011}$ & 2.779$^{\pm .022}$ & -- & 1.131$^{\pm .043}$ \\
    \hyperlink{cite.pinyoanuntapong2024mmm}{MMM} & 0.404$^{\pm .005}$ & 0.621$^{\pm .005}$ & 0.744$^{\pm .004}$ & 0.316$^{\pm .028}$ & 2.977$^{\pm .019}$ & 10.910$^{\pm .101}$ & 1.232$^{\pm .039}$ \\
    \hyperlink{cite.zhong2023attt2m}{AttT2M} & 0.413$^{\pm .006}$ & 0.632$^{\pm .006}$ & 0.751$^{\pm .006}$ & 0.870$^{\pm .039}$ & 3.039$^{\pm .021}$ & 10.960$^{\pm .123}$ & \textbf{2.281}$^{\pm .047}$ \\
    \hyperlink{cite.zou2024parco}{ParCo} & 0.430$^{\pm .004}$ & 0.649$^{\pm .007}$ & 0.772$^{\pm .006}$ & 0.453$^{\pm .027}$ & 2.820$^{\pm .028}$ & 10.950$^{\pm .094}$ & 1.245$^{\pm .022}$ \\
    \midrule
    DyCoPart (Ours) & \textbf{0.438}$^{\pm .008}$ & \textbf{0.667}$^{\pm .007}$ & \textbf{0.797}$^{\pm .005}$ & \textbf{0.185}$^{\pm .007}$ & \textbf{2.719}$^{\pm .016}$ & \textbf{11.073}$^{\pm .187}$ & 0.962$^{\pm .034}$ \\
    \bottomrule
  \end{tabular}}
\vspace{-5mm}
\end{table*}

\subsection{Datasets and Metrics}
\label{subsec:evaluation_metrics}
We evaluate on HumanML3D~\cite{guo2022generating} and KIT-ML~\cite{plappert2016kit} using the standard T2M protocol. Holistic quality is measured by R-Precision, FID, MM-Dist, Diversity, and Multimodality. We assess inter-part coordination using TC and SC, inspired by ParTY~\cite{heo2026party}, and physical artifacts using Penetrate, Float, Skate Ratio, and BLV, following Shape My Moves~\cite{liao2025shape}. Our encoder-free part-level evaluation computes KFID, NPSS, and JerkGap from recovered 3D joints across six anatomical regions, measuring local dynamics, frequency structure, and jerk-energy consistency, respectively. Metric definitions and evaluation details are provided in Appendix~\ref{app:Holistic_evaluation_metrics}--\ref{app:Part-level_evaluation_metrics}; dataset statistics are given in Appendix~\ref{app:dataset_statistics}.

\subsection{Comparison with State-of-the-arts}
To evaluate the effectiveness of DyCoPart, we compare it with recent state-of-the-art text-to-motion methods from three perspectives: holistic evaluation, coordination evaluation, and part-level evaluation. The holistic metrics assess text-motion alignment and overall motion quality on HumanML3D and KIT-ML, while the coordination and part-level metrics further measure whole-body coherence, physical plausibility, and fine-grained local articulation. We also provide qualitative comparisons to visually demonstrate the advantages of DyCoPart in generating semantically accurate, well-coordinated, and physically plausible motions.

{\color{blue}\textbf{Holistic evaluation and gain attribution.}
Table~\ref{tab:main_benchmarks} compares DyCoPart with nine baselines on both datasets. The expanded comparisons in Appendix~\ref{app:expanded_benchmarks} (Tables~\ref{tab:humanml3d_kit} and~\ref{tab:kit_extended}) show complementary strengths across methods. DyCoPart achieves stronger text--motion alignment than ParTY and Light-T2M on HumanML3D, while these methods obtain lower FID. SALAD provides stronger alignment, whereas DyCoPart achieves better FID; MoGenTS also obtains lower FID on both benchmarks. These results place DyCoPart among competitive methods without establishing uniform superiority. The internal-backbone comparison shows that the proposed modules improve both alignment and motion fidelity. This controlled comparison supports their incremental contribution, whereas comparisons between complete methods also reflect differences in backbone and training setup.
}

\vspace{-1.5mm}
\begin{table}[ht]
\centering

\caption{Quantitative comparison of \textbf{coordination quality} on HumanML3D.
We run each evaluation 20 times and report the average with 95\% confidence intervals. Bold text highlights the best scores.}
\resizebox{0.90\linewidth}{!}{
\begin{tabular}{lcccccc}
\toprule
Method 
& TC$\uparrow$ 
& SC$\uparrow$ 
& Penetrate (cm)$\downarrow$ 
& Float (cm)$\downarrow$ 
& Skate (\%)$\downarrow$ 
& BLV (cm$^2$)$\downarrow$ \\
\midrule
Real  
& $0.671^{\pm .0001}$ 
& $0.784^{\pm .0001}$ 
& $0.007^{\pm .0011}$
& $1.571^{\pm .0104}$
& $2.562^{\pm .0840}$
& $0.000^{\pm .0000}$\\
\midrule
ParCo  
& $0.417^{\pm .0002}$ 
& $0.532^{\pm .0005}$ 
& $0.489^{\pm .0107}$
& $5.751^{\pm .0341}$
& $5.417^{\pm .1210}$
& $50.687^{\pm .8750}$ \\

LGTM 
& $0.404^{\pm .0002}$ 
& $0.526^{\pm .0005}$ 
& $0.541^{\pm .0127}$
& $5.301^{\pm .0382}$
& $4.873^{\pm .0974}$
& $68.248^{\pm .9851}$ \\

T2M-GPT 
& ${0.607}^{\pm .0001}$ 
& $0.731^{\pm .0004}$ 
& $0.098^{\pm .0069}$
& $3.011^{\pm .0289}$
& $4.781^{\pm .0981}$
& $30.427^{\pm .8610}$ \\

MoMask 
& ${0.598}^{\pm .0001}$ 
& $0.754^{\pm .0004}$ 
& $0.102^{\pm .0072}$
& $3.241^{\pm .0251}$
& $4.547^{\pm .0948}$
& $28.377^{\pm .8755}$ \\

DyCoPart (Ours)
& $\textbf{0.623}^{\pm .0002}$ 
& $\textbf{0.777}^{\pm .0004}$ 
& $\textbf{0.064}^{\pm .0065}$
& $\textbf{2.984}^{\pm .0242}$
& $\textbf{2.657}^{\pm .0805}$
& $\textbf{18.003}^{\pm .4033}$ \\
\bottomrule
\end{tabular}
}

\vspace{-4.5mm}
\label{tab:coherence}
\end{table}

\textbf{Coordination evaluation.}
Table~\ref{tab:coherence} evaluates whether generated motions are coordinated across body parts and physically plausible. TC and SC measure temporal rhythm consistency and spatial body structure, respectively, where DyCoPart achieves the best scores among all generated methods and approaches real motion in SC. The physical metrics further show that DyCoPart reduces ground penetration, floating, foot skating, and bone length variance, indicating more stable contact behavior and skeletal consistency. Compared with the strongest prior results, DyCoPart improves coherence while reducing skating by 41.6\% and BLV by 36.6\%, {\color{blue}supporting stronger whole-body consistency for the complete model under this evaluation.}

\vspace{-1mm}
\begin{table}[ht]
\centering

\caption{Quantitative comparison of \textbf{part-level} motion quality on HumanML3D. We run each evaluation 20 times and report the average with 95\% confidence intervals. Bold text highlights the best scores.}
\resizebox{0.95\linewidth}{!}{
\begin{tabular}{lcccccccc}
\toprule
Method 
& Part 
& KFID$\downarrow$ 
& NPSS$\downarrow$ 
& JerkGap$\downarrow$ 
& Part 
& KFID$\downarrow$ 
& NPSS$\downarrow$ 
& JerkGap$\downarrow$ \\
\midrule
ParCo 
& \multirow{5}{*}{\makecell{Left\\Arm}} 
& $0.315^{\pm .021}$ 
& $6.918^{\pm .027}$ 
& $0.854^{\pm .008}$ 
& \multirow{5}{*}{\makecell{All Body\\Average}} 
& $0.278^{\pm .012}$ 
& $7.691^{\pm .019}$ 
& $0.789^{\pm .005}$ \\

LGTM 
&  
& $0.342^{\pm .024}$ 
& $6.874^{\pm .031}$ 
& $0.839^{\pm .009}$ 
&  
& $0.291^{\pm .014}$ 
& $7.642^{\pm .021}$ 
& $0.776^{\pm .006}$ \\

T2M-GPT 
&  
& $0.471^{\pm .029}$ 
& $7.238^{\pm .036}$ 
& $0.931^{\pm .011}$ 
&  
& $0.399^{\pm .019}$ 
& $7.918^{\pm .026}$ 
& $0.846^{\pm .008}$ \\

MoMask 
&  
& $0.286^{\pm .019}$ 
& $6.762^{\pm .024}$ 
& $0.817^{\pm .007}$ 
&  
& $0.238^{\pm .010}$ 
& $7.501^{\pm .017}$ 
& $0.745^{\pm .005}$ \\

DyCoPart (Ours)
&  
& $\textbf{0.228}^{\pm .016}$
& $\textbf{6.626}^{\pm .018}$
& $\textbf{0.782}^{\pm .004}$
&  
& $\textbf{0.191}^{\pm .007}$
& $\textbf{7.366}^{\pm .014}$
& $\textbf{0.716}^{\pm .004}$\\

\bottomrule
\end{tabular}
}

\label{tab:part_quality}
\vspace{-5mm}
\end{table}

\textbf{Part-level evaluation.}
Table~\ref{tab:part_quality} reports representative part-level results for the left arm and the average over all body parts, while the complete results for all body parts are provided in Appendix~\ref{app:full_part_level}. DyCoPart achieves the best scores across all displayed parts and metrics. Compared with MoMask, our method consistently reduces KFID, NPSS, and JerkGap, indicating more realistic local motion distributions, better temporal frequency structures, and smoother part dynamics.

\begin{figure}[ht]
  \centering
  \includegraphics[width=0.98\linewidth]{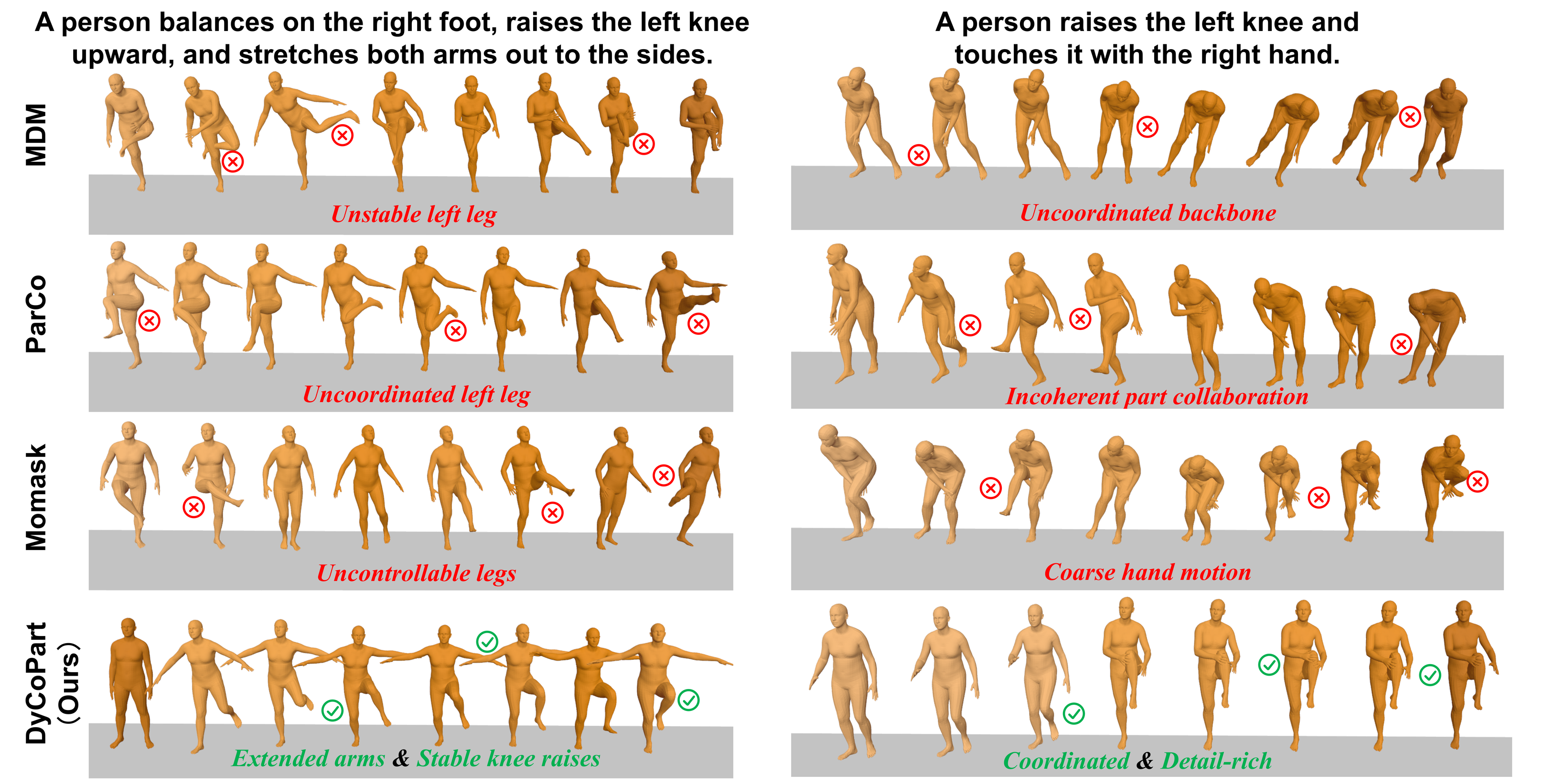}
  \vspace{-2mm}
  \caption{
Qualitative comparison on HumanML3D.
 }
  \label{fig:qualitative}
  \vspace{-5mm}
\end{figure}

\textbf{Qualitative comparisons.}
We compare our method with two holistic methods, MDM and MoMask, and one part-based method, ParCo, under two text prompts. As shown in Fig.~\ref{fig:qualitative}, MDM and MoMask often suffer from weak limb dynamics. ParCo improves part-level modeling, yet still lacks reliable inter-part coordination. In contrast, our method better follows the text descriptions and produces more natural and coherent whole-body motions. More visualizations are provided in Appendix~\ref{app:additional_qualitative}. The supplementary video provides prompt-matched comparisons with MDM, MoMask, ParCo, and SALAD to support inspection of motion continuity, local articulation, and inter-part coordination.

\begin{table}[ht]
\centering
\caption{Ablation studies on key modules and DyCoPart depth. \textbf{(a)} Key module ablation, where FP denotes fixed-part modeling, DPL denotes Dynamic Part Learning, and DCCR denotes the Directed Causal Coordination Rectifier. \textbf{(b)} Layer ablation of DyCoPart. Bold text highlights the best scores.}
\begin{minipage}[t]{0.48\linewidth}
\centering
\vspace{0.5em}
\resizebox{\linewidth}{!}{
\begin{tabular}{ccccc}
\toprule
Model & R Top 3$\uparrow$ & FID$\downarrow$ & TC$\uparrow$ & SC$\uparrow$ \\
\midrule
Baseline 
& 0.832 & 0.085 & 0.603 & 0.742 \\

Base+FP 
& 0.835 & 0.069 & 0.433 & 0.591 \\

Base+DPL 
& 0.844 & 0.058 & 0.614 & 0.769 \\

Base+FP+DCCR 
& 0.841 & 0.052 & 0.607 & 0.762 \\

DyCoPart (Ours) 
& \textbf{0.848} & \textbf{0.041} & \textbf{0.623} & \textbf{0.777} \\
\bottomrule
\end{tabular}
}

\textbf{(a) Key module ablation.}
\end{minipage}
\hfill
\begin{minipage}[t]{0.45\linewidth}
\centering
\vspace{0.5em}
\resizebox{\linewidth}{!}{
\begin{tabular}{ccccc}
\toprule
Layer & R Top 1$\uparrow$ & R Top 3$\uparrow$ & FID$\downarrow$ & MM Dist$\downarrow$ \\
\midrule
1 
& 0.551 & 0.839 & 0.059 & 2.744 \\

2 
& \textbf{0.565} & \textbf{0.848} & \textbf{0.041} & \textbf{2.682} \\

3 
& 0.561 & 0.841 & 0.048 & 2.722 \\

4 
& 0.559 & 0.843 & 0.052 & 2.713 \\

5
& 0.553 & 0.836 & 0.067 & 2.788 \\
\bottomrule
\end{tabular}
}

\textbf{(b) Layer ablation of DyCoPart.}
\end{minipage}

\label{tab:ablation}
\end{table}
\vspace{-5mm}
\subsection{Ablation Studies}

We conduct ablation studies on key modules and DyCoPart layers, as shown in Table~\ref{tab:ablation}. The baseline is a text-conditioned diffusion model with two Spatial--Temporal Mamba blocks, excluding the proposed part-modeling and coordination modules; its configuration is detailed in Appendix~\ref{app:baseline_details}. Joint local--global ablations and transfer experiments on MDM are reported in Appendices~\ref{app:joint_ablation} and~\ref{app:mdm_transfer}, respectively. 

{\color{blue}\textbf{Ablation of key modules.}
The original FP variant improves motion fidelity but weakens inter-part coordination. DPL improves both local motion quality and coordination, while adding DCCR further improves fidelity and whole-body coherence. Because original FP and DPL differ in feature processing as well as routing, the matched controls in Appendix~\ref{app:matched_routing_temporal} provide the comparison that isolates assignment rules.
}

\textbf{Layer ablation of DyCoPart.} The two-layer setting achieves the best overall results, with the highest R Top 1 and R Top 3, as well as the lowest FID and MM Dist. Increasing the number of layers does not bring further improvement. Therefore, we adopt two DyCoPart layers in our final model.

{\color{blue}\textbf{Additional controlled evaluations.}
With matched feature processing, dynamic routing outperforms both prior-only and sequence-conditioned static soft routing in motion fidelity and coordination. Within DCCR, previous-frame sources perform better than same-frame and local bidirectional alternatives; the matched controls and qualitative module comparison are provided in Appendix~\ref{app:matched_routing_temporal} (Fig.~\ref{fig:module_visualization}). The Full model also retains better motion quality and coordination under each tested part corruption than the separately trained DPL reference (Appendix~\ref{app:controlled_perturbations}, Fig.~\ref{fig:perturbation_recovery}). Common-protocol comparisons with recent methods are reported in Appendix~\ref{app:recent_methods}; noise-level reliability and conditioning-sensitivity experiments in Appendix~\ref{app:conditioning_diagnostics} examine the usefulness and limitations of the learned conditions. Human ratings also favor DyCoPart's coordination (Appendix~\ref{app:human_coordination}).
}

\section{Conclusion}
\label{conclusion}

In this paper, we presented DyCoPart, a dynamic body part coordination framework for text to motion generation. By softly routing joints into motion adaptive parts under anatomical prior guidance, DyCoPart captures fine grained local articulations while preserving whole body structure. We further introduced a directed causal coordination rectifier to propagate temporally causal messages among dynamic-part slots, enabling the model to recover coherent motion from unreliable local dynamics. Experiments on HumanML3D and KIT-ML show that DyCoPart achieves strong performance in text motion alignment, motion quality, physical plausibility, and part-level detail. These results demonstrate that dynamic-part representation and causal cross part coordination provide an effective direction for generating more realistic, expressive, and globally coherent human motions.

\section*{AI Use Statement}
Generative AI tools assisted with literature retrieval, manuscript polishing, and drafting selected passages. The authors take responsibility for the final content.

{
\small
\bibliographystyle{iclr2027_conference}
\bibliography{nips_src/sec/main}
}

\appendix

\clearpage
\appendix
\part*{Appendix}
\raggedbottom
\renewcommand{\topfraction}{0.9}
\renewcommand{\bottomfraction}{0.8}
\renewcommand{\textfraction}{0.08}
\setcounter{topnumber}{3}
\setcounter{bottomnumber}{2}
\setcounter{totalnumber}{4}

\phantomsection
\addcontentsline{toc}{section}{Appendix}

\vspace{0.5em}

\begingroup
\hypersetup{linkcolor=black}
\renewcommand{\appcontentsline}[2][black]{%
  \par\noindent\hyperref[#2]{\textcolor{#1}{\textbf{\makebox[2.2em][l]{\ref*{#2}}\nameref*{#2}}}}\par
}
\renewcommand{\appsubcontentsline}[2][black]{%
  \par\noindent\hspace{1.8em}\hyperref[#2]{\textcolor{#1}{\makebox[3.2em][l]{\ref*{#2}}\nameref*{#2}}}\par
}
\appcontentsline[blue]{app:coord_reg}

\appcontentsline{app:metrics}
\appsubcontentsline{app:Holistic_evaluation_metrics}
\appsubcontentsline{app:Coordination_evaluation_metrics}
\appsubcontentsline{app:Part-level_evaluation_metrics}

\appcontentsline{app:additional_results}
\appsubcontentsline[blue]{app:expanded_benchmarks}
\appsubcontentsline{app:full_part_level}
\appsubcontentsline[blue]{app:recent_methods}
\appsubcontentsline{app:joint_ablation}
\appsubcontentsline{app:mdm_transfer}
\appsubcontentsline{app:matched_depth}
\appsubcontentsline{app:additional_qualitative}
\appsubcontentsline{app:temporal_routing}
\appsubcontentsline[blue]{app:matched_routing_temporal}
\appsubcontentsline[blue]{app:controlled_perturbations}
\appsubcontentsline[blue]{app:conditioning_diagnostics}
\appsubcontentsline[blue]{app:human_coordination}

\appcontentsline{app:Implementation_Details}
\appsubcontentsline{app:dataset_statistics}
\appsubcontentsline{app:routing_details}
\appsubcontentsline{app:baseline_details}
\appsubcontentsline{app:computational_overhead}

\appcontentsline{app:Limitations_and_Future_Work}
\endgroup

{\color{blue}\section{Active Training Objectives}
\label{app:coord_reg}
The reported HumanML3D and KIT-ML models use the denoising and intervention objectives in Eq.~\ref{eq:active_objective}. Response, compensation, and output stability compare reference and perturbed passes; they are not penalties on the adjacency matrix.

Let $\Delta_s$ and $\Delta_o$ be the mean absolute changes of the selected slot and the other slots over the intervention window, respectively. Reference features are detached. With $[a]_+=\max(0,a)$, the losses are
\begin{equation}
\mathcal L_{\mathrm{resp}}=[0.15-\Delta_s]_+,\qquad
\mathcal L_{\mathrm{comp}}=[0.05-\Delta_o]_+.
\end{equation}
For reference and perturbed predictions $y_{\mathrm{ref}}$ and $y_{\mathrm{pert}}$,
\begin{equation}
\mathcal L_{\mathrm{stab}}=\operatorname{mean}\left|y_{\mathrm{pert}}-\operatorname{stopgrad}(y_{\mathrm{ref}})\right|.
\end{equation}
The denoising loss has weight 3. Each of these three auxiliary losses has weight 0.3 when an intervention is applied, and contributes zero otherwise. Intervention probability is 0.1 overall; conditional on intervention, masking, freezing, and Gaussian noise injection are selected uniformly. Compensation encourages changes in other slots, without independently defining the corrective direction; output stability constrains the resulting prediction.

\textbf{Inactive adjacency regularizers.} Temporal-variation, incoming-entropy, and reciprocal-edge penalties were not enabled and did not participate in optimization for any reported experiment. Their nominal coefficients (0.05, 0.02, and 0.02) were not applied. DCCR was optimized through the denoising and active intervention losses above; no result is attributed to the unused adjacency penalties.
}

\section{Evaluation metrics.}
\label{app:metrics}
\subsection{Holistic evaluation metrics.}
\label{app:Holistic_evaluation_metrics}

Following the standard text-to-motion evaluation protocol of T2M~\cite{guo2022generating}, we evaluate generated motions from four aspects: text-motion alignment, motion realism, motion diversity, and multimodality.
Let $\phi_T(\cdot)$ and $\phi_M(\cdot)$ denote the text and motion encoders used for evaluation. 
Given a test set $\{(x_i, m_i, \hat{m}_i)\}_{i=1}^{N}$, where $x_i$ is the text description, $m_i$ is the real motion, and $\hat{m}_i$ is the generated motion, we define
\begin{equation}
\mathbf{t}_i=\phi_T(x_i), \quad
\mathbf{r}_i=\phi_M(m_i), \quad
\mathbf{g}_i=\phi_M(\hat{m}_i).
\end{equation}

\textbf{R-Precision} measures whether a generated motion can retrieve its paired text from a candidate text pool.
For each generated motion $\hat{m}_i$, we construct a text set $\mathcal{C}_i$ containing its matched text $x_i$ and several mismatched texts. 
The rank of the matched text is computed according to the Euclidean distance in the joint embedding space:
\begin{equation}
\mathrm{rank}_i
=
1+
\sum_{x\in \mathcal{C}_i \setminus \{x_i\}}
\mathbb{I}
\left[
\left\|\mathbf{g}_i-\phi_T(x)\right\|_2
<
\left\|\mathbf{g}_i-\mathbf{t}_i\right\|_2
\right].
\end{equation}
The Top-$k$ R-Precision is then defined as
\begin{equation}
\mathrm{R}@k
=
\frac{1}{N}
\sum_{i=1}^{N}
\mathbb{I}\left[\mathrm{rank}_i \leq k\right],
\quad k\in\{1,2,3\}.
\end{equation}
A higher R-Precision indicates better semantic consistency between the generated motion and the input text.

\textbf{Frechet Inception Distance} evaluates the distributional gap between generated and real motions in the motion feature space.
Let $(\boldsymbol{\mu}_g,\boldsymbol{\Sigma}_g)$ and $(\boldsymbol{\mu}_r,\boldsymbol{\Sigma}_r)$ be the mean and covariance of generated and real motion features, respectively. 
FID is computed as
\begin{equation}
\mathrm{FID}
=
\left\|\boldsymbol{\mu}_g-\boldsymbol{\mu}_r\right\|_2^2
+
\mathrm{Tr}
\left(
\boldsymbol{\Sigma}_g+\boldsymbol{\Sigma}_r
-
2(\boldsymbol{\Sigma}_g\boldsymbol{\Sigma}_r)^{\frac{1}{2}}
\right).
\end{equation}
A lower FID suggests that the generated motions are closer to real motion distributions.

\textbf{MultiModal Distance} measures the feature distance between each generated motion and its corresponding text description:
\begin{equation}
\mathrm{MMDist}
=
\frac{1}{N}
\sum_{i=1}^{N}
\left\|
\mathbf{g}_i-\mathbf{t}_i
\right\|_2 .
\end{equation}
A smaller value indicates stronger text-motion alignment.

\textbf{Diversity} measures the overall variation among generated motions. 
Given $Q$ randomly sampled pairs of generated motions, denoted by $(a_q,b_q)$ with $a_q\neq b_q$, Diversity is computed as
\begin{equation}
\mathrm{Div}
=
\frac{1}{Q}
\sum_{q=1}^{Q}
\left\|
\mathbf{g}_{a_q}-\mathbf{g}_{b_q}
\right\|_2 .
\end{equation}
This metric reflects whether the generated set covers diverse motion patterns, and a value closer to real motions is preferred.

\textbf{Multimodality} evaluates whether the model can generate different plausible motions for the same text condition.
For each text $x_i$, we sample $K$ motions and denote their motion features as $\{\mathbf{g}_{i}^{k}\}_{k=1}^{K}$. 
The multimodality score is defined as
\begin{equation}
\mathrm{MMod}
=
\frac{1}{N}
\sum_{i=1}^{N}
\frac{2}{K(K-1)}
\sum_{1\leq a<b\leq K}
\left\|
\mathbf{g}_{i}^{a}-\mathbf{g}_{i}^{b}
\right\|_2 .
\end{equation}
A higher multimodality score indicates that the model can produce more diverse motion variants under the same textual description.

\subsection{Coordination evaluation metrics.}
\label{app:Coordination_evaluation_metrics}
 TC and SC measure temporal and spatial coherence among body parts, we further evaluate physical coordination using four complementary metrics, namely Penetration, Floating, Skate Ratio, and Bone Length Variance, following the physical plausibility evaluation protocol of shape-aware motion generation~\cite{liao2025shape}. 
All metrics are computed from recovered global 3D joint positions on HumanML3D, and lower values indicate better physical plausibility.

\textbf{Temporal Coherence.}
Temporal Coherence measures the temporal coordination among body parts. 
Given the recovered 3D joint positions $\hat{\mathbf{p}}_j(t)$, we divide the body into five anatomical parts: backbone, left arm, right arm, left leg, and right leg. 
For each part $g$, we compute its frame-wise RMS velocity as
\begin{equation}
x_g(t)=
\sqrt{
\frac{1}{n_g}
\sum_{j\in g}
\left\|
\hat{\mathbf{p}}_j(t)-\hat{\mathbf{p}}_j(t-1)
\right\|_2^2
},
\label{eq:tc_rms_velocity}
\end{equation}
where $n_g$ denotes the number of joints in part $g$. 
The resulting velocity signals are locally z-normalized within sliding windows, and the normalized signals of each body-part pair $(g,h)$ are compared by cross-correlation over temporal lags. 
For each window $w$, we aggregate the lag-wise correlations with a softmax-weighted expectation and penalize excessive temporal offsets:
\begin{equation}
\widetilde{R}_{g,h}^{(w)}
=
\max\left(0,\mathbb{E}_{\tau}
\left[
r_{g,h}^{(w)}(\tau)
\right]\right)
\exp\left(
-\frac{\mathbb{E}_{\tau}[|\tau|]}{\kappa}
\right),
\label{eq:tc_refined_corr}
\end{equation}
where $r_{g,h}^{(w)}(\tau)$ is the cross-correlation at lag $\tau$, and $\kappa$ controls the lag penalty. 
The final TC score is obtained by averaging $\widetilde{R}_{g,h}^{(w)}$ over all sliding windows and all body-part pairs. 
A higher TC score indicates stronger rhythmic coordination across body parts.

\paragraph{Spatial Coherence.}
Spatial Coherence evaluates whether each generated frame preserves plausible inter-part geometry. 
For each body part $g$, we first compute its centroid $\mathbf{c}_g(t)=\frac{1}{n_g}\sum_{j\in g}\hat{\mathbf{p}}_j(t)$. 
We then measure two types of spatial relations: inter-part distances $d_{g,h}(t)=\|\mathbf{c}_g(t)-\mathbf{c}_h(t)\|_2$ and limb-to-torso articulation angles $\theta_g(t)$. 
To define the reference distribution of natural human geometry, we compute the mean and standard deviation of these distances and angles from real motions in the training split. 
During evaluation, each generated frame is normalized by these reference statistics and converted into Gaussian consistency scores:
\begin{equation}
s_{g,h}^{d}(t)
=
\exp\left(
-\frac{(z_{g,h}^{d}(t))^2}{\beta_d^2}
\right),
\qquad
s_{g}^{\theta}(t)
=
\exp\left(
-\frac{(z_{g}^{\theta}(t))^2}{\beta_{\theta}^2}
\right),
\label{eq:sc_gaussian}
\end{equation}
where $z_{g,h}^{d}(t)$ and $z_g^{\theta}(t)$ are the z-scores of the distance and angle measurements, respectively. 
The final SC score is computed by averaging these consistency scores over all frames, all body-part pairs, and all limb-to-torso angle relations:
\begin{equation}
S_{\mathrm{SC}}
=
\frac{1}{T}
\sum_{t=1}^{T}
\frac{
\sum_{(g,h)\in\mathcal{P}}s_{g,h}^{d}(t)
+
\sum_{g\in\mathcal{Q}}s_{g}^{\theta}(t)
}{
|\mathcal{P}|+|\mathcal{Q}|
},
\label{eq:sc_final}
\end{equation}
where $\mathcal{P}$ denotes all body-part pairs and $\mathcal{Q}$ denotes the set of limbs. 
A higher SC score indicates that the generated motion better follows the empirical spatial structure of real human motions.

\textbf{Penetration.}
Penetration evaluates whether the generated body moves below the estimated ground plane. 
Since the absolute vertical origin of a recovered motion sequence may not always correspond to the true floor level, we follow the implementation and estimate a sequence-specific ground height from the valid frames. 
Specifically, let $\mathcal{F}$ denote the dataset-specific set of foot joints, and let $m_t\in\{0,1\}$ indicate whether frame $t$ is valid. 
The ground height is estimated as the lowest foot-joint height observed in the valid part of the sequence:
\begin{equation}
y_g
=
\min_{t:m_t=1,\; f\in\mathcal{F}}
\hat{\mathbf{p}}_{t,f}^{y}.
\end{equation}
We then compute the lowest height among all body joints at each frame,
\begin{equation}
h_t^{\min}
=
\min_{j\in\mathcal{J}}
\hat{\mathbf{p}}_{t,j}^{y},
\end{equation}
where $\mathcal{J}$ is the set of body joints. 
If $h_t^{\min}$ is lower than $y_g$, the body is considered to penetrate the ground at that frame. 
The final score averages this below-ground depth over valid frames:
\begin{equation}
\mathrm{Penetrate}
=
\frac{100}{T_v}
\sum_{t=1}^{T}
m_t\,
\max(0, y_g-h_t^{\min}),
\quad
T_v=\sum_{t=1}^{T}m_t .
\end{equation}
The factor $100$ converts the value from meters to centimeters, matching the implementation. 
A smaller value indicates that fewer body joints pass through the ground plane, and therefore the generated motion has fewer ground-intersection artifacts.

\textbf{Floating.}
Floating measures the opposite type of ground-contact error: instead of going below the floor, the body remains unnaturally above it. 
Using the same estimated ground height $y_g$, we measure the vertical gap between the lowest body joint and the ground plane when the entire body is above the ground:
\begin{equation}
\mathrm{Float}
=
\frac{100}{T_v}
\sum_{t=1}^{T}
m_t\,
\max(0, h_t^{\min}-y_g).
\end{equation}
This metric is high when no body joint, typically no foot joint, is close enough to the ground for a sustained portion of the sequence. 
It is therefore useful for detecting motions where the character appears to hover, lose support, or fail to make plausible contact with the floor. 
In the implementation, Penetration, Floating, and Skate Ratio are computed only on motions regarded as ground-based. 
A sequence is filtered out when the lowest body joint remains higher than $y_g+\delta_{\mathrm{air}}$ for at least $N_{\mathrm{air}}$ consecutive valid frames, which helps avoid penalizing naturally airborne motions such as jumping or climbing. 
The default values are $\delta_{\mathrm{air}}=0.25$ m and $N_{\mathrm{air}}=5$.

\textbf{Skate Ratio.}
Skate Ratio evaluates foot sliding during estimated ground contact. 
For each foot joint $f\in\mathcal{F}$, a contact label is first inferred from its height relative to the estimated ground:
\begin{equation}
c_{t,f}
=
m_t\,
\mathbb{I}
\left(
\hat{\mathbf{p}}_{t,f}^{y}
<
y_g+\delta_h
\right),
\end{equation}
where $\delta_h$ is the contact-height threshold. 
In the implementation, $\delta_h=0.03$ m by default. 
For frames after the first one, we compute the horizontal velocity of the foot on the ground plane:
\begin{equation}
v_{t,f}^{xz}
=
\left\|
\hat{\mathbf{p}}_{t,f}^{xz}
-
\hat{\mathbf{p}}_{t-1,f}^{xz}
\right\|_2
\cdot \mathrm{fps},
\quad t=2,\ldots,T .
\end{equation}
The skate ratio is the percentage of contact frames in which the horizontal foot velocity is larger than a velocity threshold $\delta_v$:
\begin{equation}
\mathrm{Skate}
=
100
\times
\frac{
\sum_{t=2}^{T}\sum_{f\in\mathcal{F}}
c_{t,f}
\,
\mathbb{I}
\left(
v_{t,f}^{xz}>\delta_v
\right)
}{
\max\left(
\sum_{t=2}^{T}\sum_{f\in\mathcal{F}} c_{t,f},
1
\right)
}.
\end{equation}
The default implementation uses $\delta_v=0.50$ m/s and $\mathrm{fps}=20$. 
A high Skate Ratio means that the model often predicts a foot as being close to the ground while the same foot is still moving horizontally too fast. 
This usually corresponds to visible foot sliding and indicates inconsistency among foot contact, root motion, and leg articulation.

\textbf{Bone Length Variance.}
Bone Length Variance measures whether the generated skeleton preserves stable limb proportions over time. 
For a physically consistent human motion, the lengths of limb segments should not fluctuate across frames after the 3-D joints are recovered. 
The implementation evaluates four limb chains, including the left leg, right leg, left arm, and right arm. 
For a limb chain $g\in\mathcal{G}$ with ordered joints $(j_1,\ldots,j_K)$, its total chain length at frame $t$ is computed as
\begin{equation}
L_g(t)
=
100
\sum_{r=1}^{K-1}
\left\|
\hat{\mathbf{p}}_{t,j_r}
-
\hat{\mathbf{p}}_{t,j_{r+1}}
\right\|_2 .
\end{equation}
Here the factor $100$ converts the length from meters to centimeters before computing the variance. 
The BLV score is then obtained by averaging the temporal variance of these limb-chain lengths:
\begin{equation}
\mathrm{BLV}
=
\frac{1}{|\mathcal{G}|}
\sum_{g\in\mathcal{G}}
\operatorname{Var}
\left(
\{L_g(t)\mid m_t=1\}
\right).
\end{equation}
For the full evaluation set, this value is further averaged across sequences. 
Unlike Penetration, Floating, and Skate Ratio, BLV is computed for all valid motions because it measures skeletal consistency rather than ground-contact behavior. 
A lower BLV indicates that the generated motion better maintains fixed human limb lengths, while a higher value suggests temporal distortion of the recovered skeleton.
\subsection{Part-level evaluation metrics}
\label{app:Part-level_evaluation_metrics}

We compute part-level local detail metrics from recovered global 3D joint positions. 
For each motion sequence, let \(\mathbf{p}_{t,j}\in\mathbb{R}^{3}\) denote the global 3D position of joint \(j\) at frame \(t\), where \(t=1,\ldots,T\) and \(T\) is the valid sequence length. 
Padding frames are excluded according to the motion length. 
We divide the skeleton into six semantic parts,
\begin{equation}
\mathcal{G}=\{\mathrm{Root},\mathrm{R\_Leg},\mathrm{L\_Leg},\mathrm{Backbone},\mathrm{R\_Arm},\mathrm{L\_Arm}\}.
\end{equation}
For each part \(g\in\mathcal{G}\), let \(\mathcal{J}_{g}\) be its joint set and \(|\mathcal{J}_{g}|\) be the number of joints in this part. 
The concrete joint sets follow the implementation. 
For HumanML3D, we use
\begin{equation}
\begin{aligned}
&\mathrm{Root}=\{0,1,2,3\},\quad
\mathrm{R\_Leg}=\{0,2,5,8,11\},\quad
\mathrm{L\_Leg}=\{0,1,4,7,10\},\\
&\mathrm{Backbone}=\{0,3,6,9,12,15\},\quad
\mathrm{R\_Arm}=\{9,14,17,19,21\},\quad
\mathrm{L\_Arm}=\{9,13,16,18,20\}.
\end{aligned}
\end{equation}
The KIT split uses the corresponding KIT skeleton indices. 
Root is represented by multiple root-neighboring joints rather than a single root joint, since geometric and kinetic statistics require local structure.

For each part \(g\), we use its first joint as the anchor \(a_g\). 
The local part position is defined by subtracting this anchor from all joints in the same part:
\begin{equation}
\mathbf{p}^{g,\mathrm{rel}}_{t,j}
=
\mathbf{p}_{t,j}
-
\mathbf{p}_{t,a_g},
\quad
j\in\mathcal{J}_{g}.
\end{equation}
This local coordinate form removes global translation and focuses the metric on the articulation and dynamics within the part. 
Let \(f_{\mathrm{fps}}\) denote the frame rate. 
We compute velocity, acceleration, and jerk by finite differences:
\begin{equation}
\mathbf{v}^{g}_{t,j}
=
f_{\mathrm{fps}}
\left(
\mathbf{p}^{g,\mathrm{rel}}_{t+1,j}
-
\mathbf{p}^{g,\mathrm{rel}}_{t,j}
\right),
\end{equation}
\begin{equation}
\mathbf{a}^{g}_{t,j}
=
f_{\mathrm{fps}}
\left(
\mathbf{v}^{g}_{t+1,j}
-
\mathbf{v}^{g}_{t,j}
\right),
\quad
\mathbf{r}^{g}_{t,j}
=
f_{\mathrm{fps}}
\left(
\mathbf{a}^{g}_{t+1,j}
-
\mathbf{a}^{g}_{t,j}
\right).
\end{equation}
Here, \(\mathbf{v}^{g}_{t,j}\), \(\mathbf{a}^{g}_{t,j}\), and \(\mathbf{r}^{g}_{t,j}\) denote local velocity, acceleration, and jerk, respectively. 
All reported part-level metrics are lower-is-better.

\paragraph{Part-level KFID.}
Kinetic Fréchet Distance measures whether the generated part dynamics follow the distribution of real part dynamics. 
It is inspired by the kinetic-feature Fréchet evaluation used in AIST++ and AI Choreographer~\cite{li2021ai}. 
For each sequence and part \(g\), we construct a kinetic descriptor \(\phi^{g}_{K}\) from the temporal statistics of speed, acceleration magnitude, and jerk magnitude:
\begin{equation}
s^{g}_{t,j}=\|\mathbf{v}^{g}_{t,j}\|_2,\quad
u^{g}_{t,j}=\|\mathbf{a}^{g}_{t,j}\|_2,\quad
q^{g}_{t,j}=\|\mathbf{r}^{g}_{t,j}\|_2.
\end{equation}
The descriptor contains the mean and standard deviation of \(s^{g}_{t,j}\), \(u^{g}_{t,j}\), and \(q^{g}_{t,j}\) over time for every joint in \(\mathcal{J}_{g}\):
\begin{equation}
\phi^{g}_{K}
=
[
\mu_t(s^{g}_{:,j}),
\sigma_t(s^{g}_{:,j}),
\mu_t(u^{g}_{:,j}),
\sigma_t(u^{g}_{:,j}),
\mu_t(q^{g}_{:,j}),
\sigma_t(q^{g}_{:,j})
]_{j\in\mathcal{J}_{g}}.
\end{equation}
Here, \(\mu_t(\cdot)\) and \(\sigma_t(\cdot)\) denote temporal mean and standard deviation. 
Given generated kinetic features with mean and covariance \((\mu^{g}_{K,\mathrm{gen}},\Sigma^{g}_{K,\mathrm{gen}})\), and real kinetic features with \((\mu^{g}_{K,\mathrm{real}},\Sigma^{g}_{K,\mathrm{real}})\), Part-level KFID is
\begin{equation}
\mathrm{KFID}^{g}
=
\|\mu^{g}_{K,\mathrm{gen}}-\mu^{g}_{K,\mathrm{real}}\|_2^2
+
\mathrm{Tr}
\left(
\Sigma^{g}_{K,\mathrm{gen}}
+
\Sigma^{g}_{K,\mathrm{real}}
-
2
\left(
\Sigma^{g}_{K,\mathrm{gen}}
\Sigma^{g}_{K,\mathrm{real}}
\right)^{1/2}
\right).
\end{equation}
A lower \(\mathrm{KFID}^{g}\) indicates that the generated part has more realistic local motion energy, velocity variation, acceleration patterns, and jerk statistics.

\paragraph{Part-level NPSS.}
Normalized Power Spectrum Distance measures whether the generated part preserves the temporal frequency structure of real local motion. 
It follows the normalized power spectrum similarity used in human motion prediction~\cite{gopalakrishnan2019neural}. 
For each part \(g\), we use the local velocity signal and flatten it into
\begin{equation}
\mathbf{x}^{g}\in\mathbb{R}^{(T-1)\times C_g},
\quad
C_g=3|\mathcal{J}_{g}|,
\end{equation}
where \(C_g\) is the number of velocity channels. 
The signal is centered over time, and its discrete Fourier transform is computed for each channel \(c\):
\begin{equation}
P^{g}_{c}(f)
=
|\mathcal{F}(\mathbf{x}^{g}_{:,c})(f)|^2,
\end{equation}
where \(P^{g}_{c}(f)\) is the power at frequency \(f\). 
The power spectrum is normalized over frequencies:
\begin{equation}
\bar{P}^{g}_{c}(f)
=
\frac{
P^{g}_{c}(f)
}{
\sum_{f'}P^{g}_{c}(f')+\epsilon
}.
\end{equation}
We then compute the cumulative normalized spectrum:
\begin{equation}
C^{g}_{c}(f)
=
\sum_{f'\leq f}
\bar{P}^{g}_{c}(f').
\end{equation}
For each channel, the spectral distance between generated and real motion is the \(L_1\) distance between cumulative spectra:
\begin{equation}
D^{g}_{c}
=
\sum_f
\left|
C^{g}_{c,\mathrm{gen}}(f)
-
C^{g}_{c,\mathrm{real}}(f)
\right|.
\end{equation}
Following the implementation, channels are weighted by the total real-motion power:
\begin{equation}
w^{g}_{c}
=
\frac{
\sum_f P^{g}_{c,\mathrm{real}}(f)
}{
\sum_{c'}\sum_f P^{g}_{c',\mathrm{real}}(f)+\epsilon
}.
\end{equation}
The part-level NPSS is
\begin{equation}
\mathrm{NPSS}^{g}
=
\sum_c
w^{g}_{c}D^{g}_{c}.
\end{equation}
Sequences shorter than the minimum valid length are skipped. 
A lower \(\mathrm{NPSS}^{g}\) indicates that the generated part better preserves the frequency distribution of real local motion. 
This is useful for detecting missing motion details, since over-smoothed motions tend to lose high-frequency components, while jittery motions introduce abnormal spectral energy.

\paragraph{Part-level JerkGap.}
JerkGap measures whether the local smoothness of a generated part is close to that of real motion. 
It is motivated by motion smoothness evaluation in gesture generation, where jerk is the third temporal derivative of joint positions~\cite{kucherenko2024evaluating}. 
For each part \(g\), we compute jerk energy as
\begin{equation}
E^{g}_{\mathrm{jerk}}
=
\frac{1}{(T-3)|\mathcal{J}_{g}|}
\sum_{t=1}^{T-3}
\sum_{j\in\mathcal{J}_{g}}
\|\mathbf{r}^{g}_{t,j}\|_2.
\end{equation}
Let \(E^{g}_{\mathrm{jerk,gen}}\) and \(E^{g}_{\mathrm{jerk,real}}\) denote the jerk energy of generated and real motion. 
JerkGap is defined as
\begin{equation}
\mathrm{JerkGap}^{g}
=
\frac{
|E^{g}_{\mathrm{jerk,gen}}-E^{g}_{\mathrm{jerk,real}}|
}{
E^{g}_{\mathrm{jerk,real}}+\epsilon
}.
\end{equation}
A lower \(\mathrm{JerkGap}^{g}\) means that the generated part has a smoothness level closer to real motion. 
Unlike directly minimizing jerk, this reference-based metric does not favor frozen or overly smooth motion. 
It penalizes both excessive high-frequency jitter and insufficient local motion variation.
\

\section{Additional Results and Visualizations}
\label{app:additional_results}

{\color{blue}\subsection{Expanded HumanML3D and KIT-ML Comparisons}
\label{app:expanded_benchmarks}
Tables~\ref{tab:humanml3d_kit} and~\ref{tab:kit_extended} provide the complete benchmark comparisons, including recent methods and the internal backbone. Published results retain the original methods' training and sampling configurations.
}

\begin{table}[H]
\centering\color{blue}\small
\caption{\textcolor{blue}{Expanded HumanML3D benchmark comparison. Prior-method values are reported in the original papers; internal-backbone and DyCoPart values are ours. $\pm$ denotes a reported 95\% confidence interval; intervals are shown only where available. Best in bold; second-best underlined. Diversity is ranked by distance to real motion (9.503); -- denotes unavailable values.}}
\label{tab:humanml3d_kit}
\resizebox{\linewidth}{!}{%
\begin{tabular}{lccccccc}
\toprule
Method & R@1 $\uparrow$ & R@2 $\uparrow$ & R@3 $\uparrow$ & FID $\downarrow$ & MM-Dist $\downarrow$ & Diversity $\rightarrow$ & MModality $\uparrow$ \\
\midrule
Real motions & 0.511$^{\pm .003}$ & 0.703$^{\pm .003}$ & 0.797$^{\pm .002}$ & 0.002$^{\pm .000}$ & 2.974$^{\pm .008}$ & 9.503$^{\pm .065}$ & -- \\
MDM & 0.320$^{\pm .005}$ & 0.498$^{\pm .004}$ & 0.611$^{\pm .007}$ & 0.544$^{\pm .044}$ & 5.566$^{\pm .027}$ & 9.559$^{\pm .086}$ & \textbf{2.799}$^{\pm .072}$ \\
MotionDiffuse & 0.491$^{\pm .001}$ & 0.681$^{\pm .001}$ & 0.782$^{\pm .001}$ & 0.630$^{\pm .001}$ & 3.113$^{\pm .001}$ & 9.410$^{\pm .049}$ & 1.553$^{\pm .042}$ \\
MLD & 0.481$^{\pm .003}$ & 0.673$^{\pm .003}$ & 0.772$^{\pm .002}$ & 0.473$^{\pm .013}$ & 3.196$^{\pm .010}$ & 9.724$^{\pm .082}$ & 2.413$^{\pm .079}$ \\
T2M Mamba & 0.506$^{\pm .002}$ & 0.696$^{\pm .002}$ & 0.793$^{\pm .002}$ & 0.068$^{\pm .004}$ & 3.034$^{\pm .007}$ & \textbf{9.497}$^{\pm .010}$ & 2.310$^{\pm .065}$ \\
T2M-GPT & 0.492$^{\pm .003}$ & 0.679$^{\pm .002}$ & 0.775$^{\pm .002}$ & 0.141$^{\pm .005}$ & 3.121$^{\pm .009}$ & 9.722$^{\pm .082}$ & 1.831$^{\pm .048}$ \\
MoMask & 0.521$^{\pm .002}$ & 0.713$^{\pm .002}$ & 0.807$^{\pm .002}$ & 0.045$^{\pm .002}$ & 2.958$^{\pm .008}$ & -- & 1.241$^{\pm .040}$ \\
MMM & 0.504$^{\pm .003}$ & 0.696$^{\pm .003}$ & 0.794$^{\pm .002}$ & 0.080$^{\pm .003}$ & 2.998$^{\pm .007}$ & 9.411$^{\pm .058}$ & 1.164$^{\pm .041}$ \\
AttT2M & 0.499$^{\pm .003}$ & 0.690$^{\pm .002}$ & 0.786$^{\pm .002}$ & 0.112$^{\pm .006}$ & 3.038$^{\pm .007}$ & 9.700$^{\pm .090}$ & 2.452$^{\pm .051}$ \\
ParCo & 0.515$^{\pm .003}$ & 0.706$^{\pm .003}$ & 0.801$^{\pm .002}$ & 0.109$^{\pm .005}$ & 2.927$^{\pm .008}$ & 9.576$^{\pm .088}$ & 1.382$^{\pm .060}$ \\
MoGenTS & 0.529$^{\pm .003}$ & 0.719$^{\pm .002}$ & 0.812$^{\pm .002}$ & \underline{0.033}$^{\pm .001}$ & 2.867$^{\pm .006}$ & 9.570$^{\pm .077}$ & -- \\
SALAD & \textbf{0.581}$^{\pm .003}$ & \textbf{0.769}$^{\pm .003}$ & \textbf{0.857}$^{\pm .002}$ & 0.076$^{\pm .002}$ & \textbf{2.649}$^{\pm .009}$ & 9.696$^{\pm .096}$ & 1.751$^{\pm .062}$ \\
Light-T2M & 0.511$^{\pm .003}$ & 0.699$^{\pm .002}$ & 0.795$^{\pm .002}$ & 0.040$^{\pm .002}$ & 3.002$^{\pm .008}$ & -- & 1.670$^{\pm .061}$ \\
LGTM & 0.490 & 0.689 & 0.788 & 0.218 & 3.013 & 9.638 & -- \\
HiSTF Mamba & 0.537$^{\pm .002}$ & 0.724$^{\pm .002}$ & 0.813$^{\pm .002}$ & 0.039$^{\pm .002}$ & 2.884$^{\pm .008}$ & 9.689$^{\pm .091}$ & 1.701$^{\pm .064}$ \\
ParTY & 0.550$^{\pm .003}$ & 0.744$^{\pm .003}$ & 0.836$^{\pm .003}$ & 0.035$^{\pm .002}$ & 2.779$^{\pm .006}$ & \underline{9.534}$^{\pm .066}$ & 2.155$^{\pm .046}$ \\
BiPO & 0.523$^{\pm .003}$ & 0.714$^{\pm .002}$ & 0.809$^{\pm .002}$ & \textbf{0.030}$^{\pm .002}$ & 2.880$^{\pm .009}$ & 9.556$^{\pm .076}$ & 1.374$^{\pm .047}$ \\
Internal backbone & 0.547 & 0.745 & 0.832 & 0.085 & 2.774 & 9.618 & \underline{2.561} \\
DyCoPart (Ours) & \underline{0.565}$^{\pm .002}$ & \underline{0.761}$^{\pm .002}$ & \underline{0.848}$^{\pm .002}$ & 0.041$^{\pm .001}$ & \underline{2.682}$^{\pm .006}$ & 9.661$^{\pm .078}$ & 2.529$^{\pm .044}$ \\
\bottomrule
\end{tabular}}
\end{table}

\begin{table}[H]
\centering\color{blue}\small
\caption{\textcolor{blue}{Expanded KIT-ML benchmark comparison. Prior-method values are reported in the original papers; internal-backbone and DyCoPart values are ours. $\pm$ denotes a reported 95\% confidence interval; intervals are shown only where available. Best in bold; second-best underlined. Diversity is ranked by distance to real motion (11.08); -- denotes unavailable values.}}
\label{tab:kit_extended}
\resizebox{\linewidth}{!}{%
\begin{tabular}{lccccccc}
\toprule
Method & R@1 $\uparrow$ & R@2 $\uparrow$ & R@3 $\uparrow$ & FID $\downarrow$ & MM-Dist $\downarrow$ & Diversity $\rightarrow$ & MModality $\uparrow$ \\
\midrule
Real motions & 0.424$^{\pm .005}$ & 0.649$^{\pm .006}$ & 0.779$^{\pm .006}$ & 0.031$^{\pm .004}$ & 2.788$^{\pm .012}$ & 11.08$^{\pm .097}$ & -- \\
MDM & 0.164$^{\pm .004}$ & 0.291$^{\pm .004}$ & 0.396$^{\pm .004}$ & 0.497$^{\pm .021}$ & 9.191$^{\pm .022}$ & 10.85$^{\pm .109}$ & 1.907$^{\pm .214}$ \\
MotionDiffuse & 0.417$^{\pm .004}$ & 0.621$^{\pm .004}$ & 0.739$^{\pm .004}$ & 1.954$^{\pm .062}$ & 2.958$^{\pm .005}$ & 11.10$^{\pm .143}$ & 0.730$^{\pm .013}$ \\
MLD & 0.390$^{\pm .008}$ & 0.609$^{\pm .008}$ & 0.734$^{\pm .007}$ & 0.404$^{\pm .027}$ & 3.204$^{\pm .027}$ & 10.80$^{\pm .117}$ & \underline{2.192}$^{\pm .071}$ \\
T2M Mamba & 0.437$^{\pm .006}$ & 0.659$^{\pm .006}$ & 0.784$^{\pm .006}$ & 0.195$^{\pm .021}$ & 2.756$^{\pm .018}$ & 10.92$^{\pm .096}$ & 1.512$^{\pm .088}$ \\
T2M-GPT & 0.416$^{\pm .006}$ & 0.627$^{\pm .006}$ & 0.745$^{\pm .006}$ & 0.514$^{\pm .029}$ & 3.007$^{\pm .023}$ & 10.921$^{\pm .108}$ & 1.570$^{\pm .039}$ \\
MoMask & 0.433$^{\pm .007}$ & 0.656$^{\pm .005}$ & 0.781$^{\pm .005}$ & 0.204$^{\pm .011}$ & 2.779$^{\pm .022}$ & -- & 1.131$^{\pm .043}$ \\
MMM & 0.404$^{\pm .005}$ & 0.621$^{\pm .005}$ & 0.744$^{\pm .004}$ & 0.316$^{\pm .028}$ & 2.977$^{\pm .019}$ & 10.910$^{\pm .101}$ & 1.232$^{\pm .039}$ \\
AttT2M & 0.413$^{\pm .006}$ & 0.632$^{\pm .006}$ & 0.751$^{\pm .006}$ & 0.870$^{\pm .039}$ & 3.039$^{\pm .021}$ & 10.960$^{\pm .123}$ & \textbf{2.281}$^{\pm .047}$ \\
ParCo & 0.430$^{\pm .004}$ & 0.649$^{\pm .007}$ & 0.772$^{\pm .006}$ & 0.453$^{\pm .027}$ & 2.820$^{\pm .028}$ & 10.950$^{\pm .094}$ & 1.245$^{\pm .022}$ \\
MoGenTS & 0.445$^{\pm .006}$ & 0.671$^{\pm .006}$ & 0.797$^{\pm .005}$ & \textbf{0.143}$^{\pm .004}$ & 2.711$^{\pm .024}$ & 10.918$^{\pm .090}$ & -- \\
SALAD & \textbf{0.477}$^{\pm .006}$ & \textbf{0.711}$^{\pm .005}$ & \textbf{0.828}$^{\pm .005}$ & 0.296$^{\pm .012}$ & \textbf{2.585}$^{\pm .016}$ & \underline{11.097}$^{\pm .095}$ & 1.004$^{\pm .040}$ \\
Light-T2M & 0.444$^{\pm .006}$ & 0.670$^{\pm .007}$ & 0.794$^{\pm .005}$ & 0.161$^{\pm .009}$ & 2.746$^{\pm .016}$ & -- & 1.005$^{\pm .036}$ \\
HiSTF Mamba & \underline{0.458}$^{\pm .006}$ & 0.678$^{\pm .007}$ & 0.798$^{\pm .004}$ & 0.217$^{\pm .009}$ & 2.737$^{\pm .017}$ & 11.160$^{\pm .217}$ & 1.058$^{\pm .028}$ \\
ParTY & 0.449$^{\pm .006}$ & \underline{0.680}$^{\pm .007}$ & \underline{0.804}$^{\pm .006}$ & \underline{0.155}$^{\pm .014}$ & 2.694$^{\pm .030}$ & 11.210$^{\pm .082}$ & 1.166$^{\pm .049}$ \\
BiPO & 0.444$^{\pm .005}$ & 0.674$^{\pm .006}$ & 0.803$^{\pm .005}$ & 0.164$^{\pm .008}$ & \underline{2.658}$^{\pm .015}$ & 10.833$^{\pm .111}$ & 1.098$^{\pm .047}$ \\
Internal backbone & 0.421 & 0.648 & 0.772 & 0.204 & 2.824 & 10.951 & -- \\
DyCoPart (Ours) & 0.438$^{\pm .008}$ & 0.667$^{\pm .007}$ & 0.797$^{\pm .005}$ & 0.185$^{\pm .007}$ & 2.719$^{\pm .016}$ & \textbf{11.073}$^{\pm .187}$ & 0.962$^{\pm .034}$ \\
\bottomrule
\end{tabular}}
\end{table}

\subsection{Full Part-level Evaluation}
\label{app:full_part_level}

\begin{table}[H]
\caption{Quantitative comparison of \textbf{part-level} motion quality on HumanML3D. We run each evaluation 20 times and report the average with 95\% confidence intervals. Bold text highlights the best scores.}

\centering
\resizebox{\linewidth}{!}{
\begin{tabular}{lcccccccc}
\toprule
Method 
& Part 
& KFID$\downarrow$ 
& NPSS$\downarrow$ 
& JerkGap$\downarrow$ 
& Part 
& KFID$\downarrow$ 
& NPSS$\downarrow$ 
& JerkGap$\downarrow$ \\
\midrule

ParCo 
& \multirow{5}{*}{\makecell{Left\\Arm}} 
& $0.315^{\pm .021}$ 
& $6.918^{\pm .027}$ 
& $0.854^{\pm .008}$ 
& \multirow{5}{*}{\makecell{Right\\Arm}} 
& $0.529^{\pm .028}$ 
& $7.043^{\pm .025}$ 
& $0.949^{\pm .008}$ \\

LGTM 
&  
& $0.342^{\pm .024}$ 
& $6.874^{\pm .031}$ 
& $0.839^{\pm .009}$ 
&  
& $0.547^{\pm .032}$ 
& $7.000^{\pm .029}$ 
& $0.935^{\pm .009}$ \\

T2M-GPT 
&  
& $0.471^{\pm .029}$ 
& $7.238^{\pm .036}$ 
& $0.931^{\pm .011}$ 
&  
& $0.752^{\pm .039}$ 
& $7.240^{\pm .033}$ 
& $1.017^{\pm .011}$ \\

MoMask 
&  
& $0.286^{\pm .019}$ 
& $6.762^{\pm .024}$ 
& $0.817^{\pm .007}$ 
&  
& $0.442^{\pm .025}$ 
& $6.843^{\pm .022}$ 
& $0.886^{\pm .007}$ \\

Ours
&  
& $\textbf{0.228}^{\pm .016}$
& $\textbf{6.626}^{\pm .018}$
& $\textbf{0.782}^{\pm .004}$
&  
& $\textbf{0.346}^{\pm .021}$
& $\textbf{6.723}^{\pm .016}$
& $\textbf{0.853}^{\pm .004}$ \\
\midrule

ParCo 
& \multirow{5}{*}{\makecell{Left\\Leg}} 
& $0.351^{\pm .017}$ 
& $7.386^{\pm .031}$ 
& $0.737^{\pm .006}$ 
& \multirow{5}{*}{\makecell{Right\\Leg}} 
& $0.375^{\pm .015}$ 
& $7.247^{\pm .029}$ 
& $0.716^{\pm .005}$ \\

LGTM 
&  
& $0.378^{\pm .020}$ 
& $7.314^{\pm .028}$ 
& $0.721^{\pm .007}$ 
&  
& $0.389^{\pm .018}$ 
& $7.203^{\pm .026}$ 
& $0.706^{\pm .006}$ \\

T2M-GPT 
&  
& $0.502^{\pm .026}$ 
& $7.642^{\pm .041}$ 
& $0.798^{\pm .010}$ 
&  
& $0.535^{\pm .023}$ 
& $7.451^{\pm .038}$ 
& $0.769^{\pm .008}$ \\

MoMask 
&  
& $0.312^{\pm .014}$ 
& $7.188^{\pm .026}$ 
& $0.692^{\pm .005}$ 
&  
& $0.313^{\pm .013}$ 
& $7.042^{\pm .024}$ 
& $0.670^{\pm .004}$ \\

Ours
&  
& $\textbf{0.263}^{\pm .010}$ 
& $\textbf{7.033}^{\pm .019}$
& $\textbf{0.658}^{\pm .004}$
&  
& $\textbf{0.246}^{\pm .009}$
& $\textbf{6.918}^{\pm .018}$
& $\textbf{0.645}^{\pm .004}$ \\
\midrule

ParCo 
& \multirow{5}{*}{Backbone} 
& $0.087^{\pm .004}$ 
& $8.046^{\pm .022}$ 
& $0.864^{\pm .006}$ 
& \multirow{5}{*}{Root} 
& $0.011^{\pm .001}$ 
& $9.506^{\pm .023}$ 
& $0.614^{\pm .006}$ \\

LGTM 
&  
& $0.079^{\pm .005}$ 
& $8.012^{\pm .020}$ 
& $0.849^{\pm .005}$ 
&  
& $0.011^{\pm .001}$ 
& $9.449^{\pm .021}$ 
& $0.606^{\pm .005}$ \\

T2M-GPT 
&  
& $0.118^{\pm .007}$ 
& $8.163^{\pm .027}$ 
& $0.902^{\pm .008}$ 
&  
& $0.016^{\pm .002}$ 
& $9.774^{\pm .029}$ 
& $0.659^{\pm .009}$ \\

MoMask 
&  
& $0.066^{\pm .003}$ 
& $7.934^{\pm .018}$ 
& $0.831^{\pm .005}$ 
&  
& $0.009^{\pm .001}$ 
& $9.237^{\pm .019}$ 
& $0.574^{\pm .005}$ \\

Ours
&  
& $\textbf{0.054}^{\pm .002}$
& $\textbf{7.819}^{\pm .019}$
& $\textbf{0.802}^{\pm .004}$
&  
& $\textbf{0.007}^{\pm .0005}$
& $\textbf{9.075}^{\pm .021}$
& $\textbf{0.553}^{\pm .004}$ \\

\bottomrule
\end{tabular}
}

\label{tab:part_quality_full}
\end{table}

Table~\ref{tab:part_quality_full} provides the complete part-level evaluation on HumanML3D. Unlike the main paper, which reports representative results on the left arm, left leg, and backbone due to space limits, this appendix includes all six semantic parts, namely Root, left and right legs, Backbone, and left and right arms. DyCoPart consistently achieves the best performance across all parts and all reported metrics, including KFID, NPSS, and JerkGap. Averaged over the six parts, DyCoPart improves over the strongest baseline MoMask by reducing KFID from 0.238 to 0.191, NPSS from 7.501 to 7.366, and JerkGap from 0.745 to 0.716.

The improvements are most evident on highly articulated limbs. For the arms, DyCoPart reduces KFID from 0.286 to 0.228 on the left arm and from 0.442 to 0.346 on the right arm, showing that dynamic part routing better captures fine-grained local articulation. For the legs, DyCoPart reduces KFID from 0.312 to 0.263 on the left leg and from 0.313 to 0.246 on the right leg, while also lowering JerkGap from 0.692 to 0.658 and from 0.670 to 0.645, respectively. These results indicate more realistic leg dynamics and smoother contact-related motion. The backbone and root also show consistent gains, suggesting that the improved local expressiveness does not sacrifice central body stability. Overall, the full part-level results further support our design: motion-adaptive dynamic parts improve local motion quality, while directed causal coordination helps preserve coherent whole-body dynamics.

{\color{blue}\subsection{Recent Methods: Evaluation Scope}
\label{app:recent_methods}
The expanded benchmark tables include published results for recent joint-aware and part-based methods, together with our internal backbone. Published values characterize the original methods with their own training and sampling configurations; they are not controlled architecture ablations. The common-protocol local evaluation in Table~\ref{tab:recent_local} instead uses the same HumanML3D test split and evaluation pipeline for Light-T2M, SALAD, and DyCoPart.

ParTY's public repository at the time of this comparison contains setup and evaluation resources but lacks the motion-generation implementation and pretrained generator weights required to regenerate samples. We therefore report its published standard benchmark values without claiming a common-protocol local-articulation or coordination comparison. The release limitation concerns generation resources, not the existence of a public repository.
}

\begin{table}[H]
\centering\color{blue}\small
\caption{\textcolor{blue}{Local motion, coordination, and physical plausibility on the same HumanML3D test split and evaluation pipeline. Part metrics are six-part averages. Best in bold; second-best underlined.}}
\label{tab:recent_local}
\resizebox{0.8\linewidth}{!}{%
\begin{tabular}{lcccccc}
\toprule
Method & KFID $\downarrow$ & NPSS $\downarrow$ & JerkGap $\downarrow$ & TC $\uparrow$ & SC $\uparrow$ & Skate (\%) $\downarrow$ \\
\midrule
Light-T2M & 0.281 & 7.612 & 0.774 & \underline{0.615} & \underline{0.766} & \underline{3.486} \\
SALAD & \underline{0.221} & \underline{7.438} & \underline{0.733} & 0.594 & 0.748 & 4.176 \\
DyCoPart (Ours) & \textbf{0.191} & \textbf{7.366} & \textbf{0.716} & \textbf{0.623} & \textbf{0.777} & \textbf{2.657} \\
\bottomrule
\end{tabular}}
\end{table}
{\color{blue}\textbf{Local quality and coordination against recent methods.}
Table~\ref{tab:recent_local} gives DyCoPart the best values on all six metrics among these three methods. Relative to SALAD, KFID decreases from 0.221 to 0.191; relative to Light-T2M, TC/SC increase from 0.615/0.766 to 0.623/0.777 and Skate decreases from 3.486\% to 2.657\%. ParTY's published standard metrics are included above, but its released resources lack the generator implementation and pretrained generator weights needed for this common-protocol reevaluation (Appendix~\ref{app:recent_methods}).
}

\subsection{Joint Evaluation of Local Articulation and Global Coordination}
\label{app:joint_ablation}
We isolate the contributions of fixed-part modeling (FP), Dynamic Part Learning (DPL), and the Directed Causal Coordination Rectifier (DCCR) using a common Spatial--Temporal Mamba backbone and training protocol. Appendix~\ref{app:baseline_details} specifies the baseline. Table~\ref{tab:app_joint_ablation} combines holistic and part-level quality with coordination and physical-plausibility metrics, allowing improvements in local articulation to be assessed alongside their effects on the whole body.

\begin{table}[H]
\centering
\small
\caption{Same-backbone module ablation on HumanML3D. Each added component is relative to the same baseline. Part-level metrics are averaged over six parts. All entries are point estimates.}
\label{tab:app_joint_ablation}
\textbf{(a) Holistic and part-level motion quality}\par\smallskip
\begin{tabular}{lccccc}
\toprule
Variant & R Top-3 $\uparrow$ & FID $\downarrow$ & KFID $\downarrow$ & NPSS $\downarrow$ & JerkGap $\downarrow$ \\
\midrule
Baseline & 0.832 & 0.085 & 0.334 & 7.846 & 0.832 \\
\quad + FP & 0.835 & 0.069 & 0.267 & 7.632 & 0.779 \\
\quad + DPL & 0.844 & 0.058 & 0.218 & 7.441 & 0.732 \\
\quad + FP + DCCR & 0.841 & 0.052 & 0.258 & 7.587 & 0.767 \\
DyCoPart (Full) & \textbf{0.848} & \textbf{0.041} & \textbf{0.191} & \textbf{7.366} & \textbf{0.716} \\
\bottomrule
\end{tabular}
\par\medskip
\textbf{(b) Whole-body coordination and physical plausibility}\par\smallskip
\resizebox{\linewidth}{!}{%
\begin{tabular}{lcccccc}
\toprule
Variant & TC $\uparrow$ & SC $\uparrow$ & Penetrate (cm) $\downarrow$ & Float (cm) $\downarrow$ & Skate (\%) $\downarrow$ & BLV (cm$^2$) $\downarrow$ \\
\midrule
Baseline & 0.603 & 0.742 & 0.116 & 3.286 & 4.618 & 31.274 \\
\quad + FP & 0.433 & 0.591 & 0.451 & 5.516 & 5.183 & 47.916 \\
\quad + DPL & 0.614 & 0.769 & 0.081 & 3.037 & 3.691 & 23.548 \\
\quad + FP + DCCR & 0.607 & 0.762 & 0.094 & 3.128 & 3.844 & 25.763 \\
DyCoPart (Full) & \textbf{0.623} & \textbf{0.777} & \textbf{0.064} & \textbf{2.984} & \textbf{2.657} & \textbf{18.003} \\
\bottomrule
\end{tabular}}
\end{table}

FP improves all three part-level metrics over the baseline but reduces TC from 0.603 to 0.433 and SC from 0.742 to 0.591, while increasing every reported physical-artifact metric. {\color{blue}This is the local--global tension observed for the original FP implementation. FP and DPL differ in feature encoding as well as routing; the matched controls in Table~\ref{tab:routing_control} isolate assignment rules.} DPL lowers KFID from 0.334 to 0.218 while improving both TC and SC. Keeping the fixed-part representation and adding DCCR restores TC/SC to 0.607/0.762 and reduces Skate from 5.183\% to 3.844\%. Their combination obtains the best point estimates across the reported metrics. These comparisons identify the modules' incremental effects beyond the strong backbone, without attributing the baseline's absolute performance to DPL or DCCR.

\subsection{Cross-Backbone Evaluation on MDM}
\label{app:mdm_transfer}
We integrate the proposed modules into MDM~\cite{tevet2022human} to test their effects on a different backbone. All variants in Table~\ref{tab:app_mdm_transfer} use the same 15-step UniPC sampler and identical evaluation settings. This controlled experiment uses a different sampling budget from the 20-step DyCoPart configuration in Appendix~\ref{app:Implementation_Details} and from the original 1,000-step MDM sampler. The reproduced MDM row therefore serves as the reference for comparisons within this table.

\begin{table}[H]
\centering
\small
\caption{Cross-backbone module evaluation on HumanML3D using a common 15-step UniPC sampler. Part-level metrics are six-part averages. These are point estimates under the controlled protocol described in Appendix~\ref{app:mdm_transfer}.}
\label{tab:app_mdm_transfer}
\textbf{(a) Holistic and part-level motion quality}\par\smallskip
\begin{tabular}{lccccc}
\toprule
Variant & R Top-3 $\uparrow$ & FID $\downarrow$ & KFID $\downarrow$ & NPSS $\downarrow$ & JerkGap $\downarrow$ \\
\midrule
MDM & 0.768 & 0.289 & 0.267 & 7.592 & 0.773 \\
MDM + DPL & 0.796 & 0.093 & 0.219 & 7.422 & 0.727 \\
MDM + FP + DCCR & 0.813 & 0.078 & 0.244 & 7.508 & 0.748 \\
MDM + DPL + DCCR & \textbf{0.837} & \textbf{0.046} & \textbf{0.203} & \textbf{7.389} & \textbf{0.721} \\
\bottomrule
\end{tabular}
\par\medskip
\textbf{(b) Whole-body coordination and physical plausibility}\par\smallskip
\resizebox{\linewidth}{!}{%
\begin{tabular}{lcccccc}
\toprule
Variant & TC $\uparrow$ & SC $\uparrow$ & Penetrate (cm) $\downarrow$ & Float (cm) $\downarrow$ & Skate (\%) $\downarrow$ & BLV (cm$^2$) $\downarrow$ \\
\midrule
MDM & 0.592 & 0.746 & 0.116 & 3.386 & 4.783 & 30.462 \\
MDM + DPL & 0.605 & 0.766 & 0.086 & 3.131 & 3.824 & 22.964 \\
MDM + FP + DCCR & 0.607 & 0.764 & 0.094 & 3.168 & 3.706 & 24.318 \\
MDM + DPL + DCCR & \textbf{0.620} & \textbf{0.775} & \textbf{0.068} & \textbf{3.026} & \textbf{2.741} & \textbf{18.526} \\
\bottomrule
\end{tabular}}
\end{table}

Adding DPL improves R Top-3 from 0.768 to 0.796 and reduces FID from 0.289 to 0.093. Adding DCCR to DPL further improves them to 0.837 and 0.046. Relative to the reproduced MDM baseline, the full variant reduces KFID by 24.0\%, Skate by 42.7\%, and BLV by 39.2\%, while increasing TC/SC from 0.592/0.746 to 0.620/0.775. Together with Appendix~\ref{app:joint_ablation}, these results support improvements from DPL and DCCR on both evaluated backbones under their respective controlled protocols.

\subsection{Matched Depth Analysis}
\label{app:matched_depth}
We compare one to five layers of the Spatial--Temporal Mamba baseline and DyCoPart. All depth variants use the same learning rate and training hyperparameters, are trained for up to 300 epochs, and select their best checkpoints by validation performance. Table~\ref{tab:app_matched_depth} reports the matched comparisons.

\begin{table}[H]
\centering
\small
\caption{Matched depth ablation on HumanML3D. Hyperparameters are shared across depths rather than separately optimized for each depth.}
\label{tab:app_matched_depth}
\begin{tabular}{ccccc}
\toprule
 & \multicolumn{2}{c}{R Top-3 $\uparrow$} & \multicolumn{2}{c}{FID $\downarrow$} \\
\cmidrule(lr){2-3}\cmidrule(lr){4-5}
Layers & Baseline & DyCoPart & Baseline & DyCoPart \\
\midrule
1 & 0.814 & 0.839 & 0.113 & 0.059 \\
2 & \textbf{0.832} & \textbf{0.848} & \textbf{0.085} & \textbf{0.041} \\
3 & 0.816 & 0.841 & 0.122 & 0.048 \\
4 & 0.804 & 0.843 & 0.143 & 0.052 \\
5 & 0.799 & 0.836 & 0.168 & 0.067 \\
\bottomrule
\end{tabular}
\end{table}

DyCoPart outperforms the matched baseline at every evaluated depth, but both models obtain their best results at two layers. Thus, two layers is the best observed setting under this training setup. The results establish module benefits at the tested depths, while the cause of the shared non-monotonic trend remains unresolved. They do not distinguish possible feature over-smoothing from dataset scale or training-budget effects, nor establish improved scalability with network depth. Appendix~\ref{app:Limitations_and_Future_Work} discusses this boundary alongside the generalization limits.

\subsection{Additional Qualitative Results}
\label{app:additional_qualitative}
\begin{figure}[!htb]
  \centering
  \includegraphics[width=0.98\linewidth]{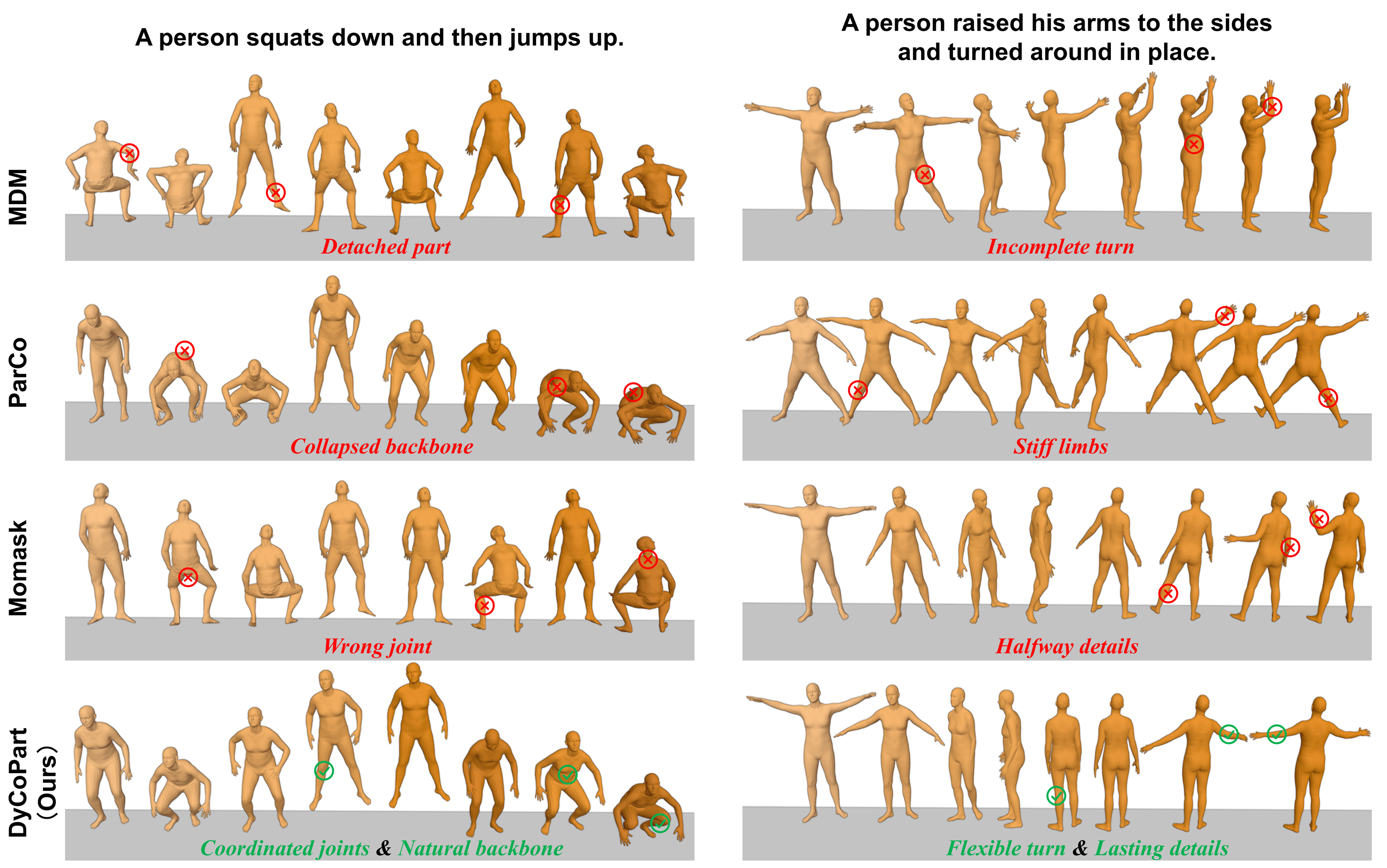}
  \vspace{-2mm}
  \caption{
Qualitative comparison on HumanML3D.
 }
  \label{fig:additional_qualitative}
\end{figure}

Fig.~\ref{fig:additional_qualitative} presents additional qualitative comparisons under two text  prompts involving squat-jump transitions and in-place turning with raised arms. 
For the squat-and-jump motion, MDM captures the coarse action but produces detached body parts, while ParCo suffers from a collapsed backbone and MoMask shows incorrect joint configurations. 
In contrast, DyCoPart preserves coordinated joint movement and maintains a natural backbone during both squatting and jumping.

For the turning motion, MDM performs an incomplete turn, ParCo generates stiff limb motions, and MoMask loses fine action details halfway through the sequence. 
Our method better preserves the raised-arm posture throughout the turn and produces smoother whole-body coordination. 
These results further show that DyCoPart improves both local limb quality and global body consistency, especially for motions requiring strong inter-part coordination.

\subsection{Temporal Changes in Dynamic Part Routing}
\label{app:temporal_routing}
To complement the raised-arm turning example in Appendix~\ref{app:additional_qualitative}, we inspect the prompt ``a person raises both arms to the sides and turns around in place.'' Table~\ref{tab:app_temporal_routing} reports routing statistics at frames 50 and 100. Each entry is the normalized sum of the joint-to-slot weights $m_{t,j,p}$ over joints belonging to the indicated anatomical region; ``Others'' collects the remaining destination slots.

\begin{table}[H]
\centering
\small
\caption{Routing changes during raised-arm turning. For each region and frame, the three destination weights sum to one.}
\label{tab:app_temporal_routing}
\begin{tabular}{clccc}
\toprule
 & & \multicolumn{3}{c}{Aggregated routing weights} \\
\cmidrule(lr){3-5}
Frame & Motion phase & Own slot & Central slot & Others \\
\midrule
\multicolumn{5}{l}{\textit{Left-arm region: own slot = L\_Arm; central slot = Backbone}} \\
50 & Arms raised / turn begins & 0.71 & 0.21 & 0.08 \\
100 & Active turning / foot pivot & 0.55 & 0.29 & 0.16 \\
\midrule
\multicolumn{5}{l}{\textit{Left-leg region: own slot = L\_Leg; central slot = Root}} \\
50 & Arms raised / turn begins & 0.77 & 0.16 & 0.07 \\
100 & Active turning / foot pivot & 0.63 & 0.23 & 0.14 \\
\bottomrule
\end{tabular}
\end{table}

At frame 50, most routing mass remains on the corresponding anatomical slots. At frame 100, the left-arm weight on Backbone increases from 0.21 to 0.29, and the left-leg weight on Root increases from 0.16 to 0.23. In this example, the same anatomical anchors support a changing distribution of joint contributions as the motion enters active turning. The statistics illustrate motion-dependent routing while retaining the semantic identity of the dominant slots.

\begin{figure}[H]
  \centering
  \includegraphics[width=\linewidth]{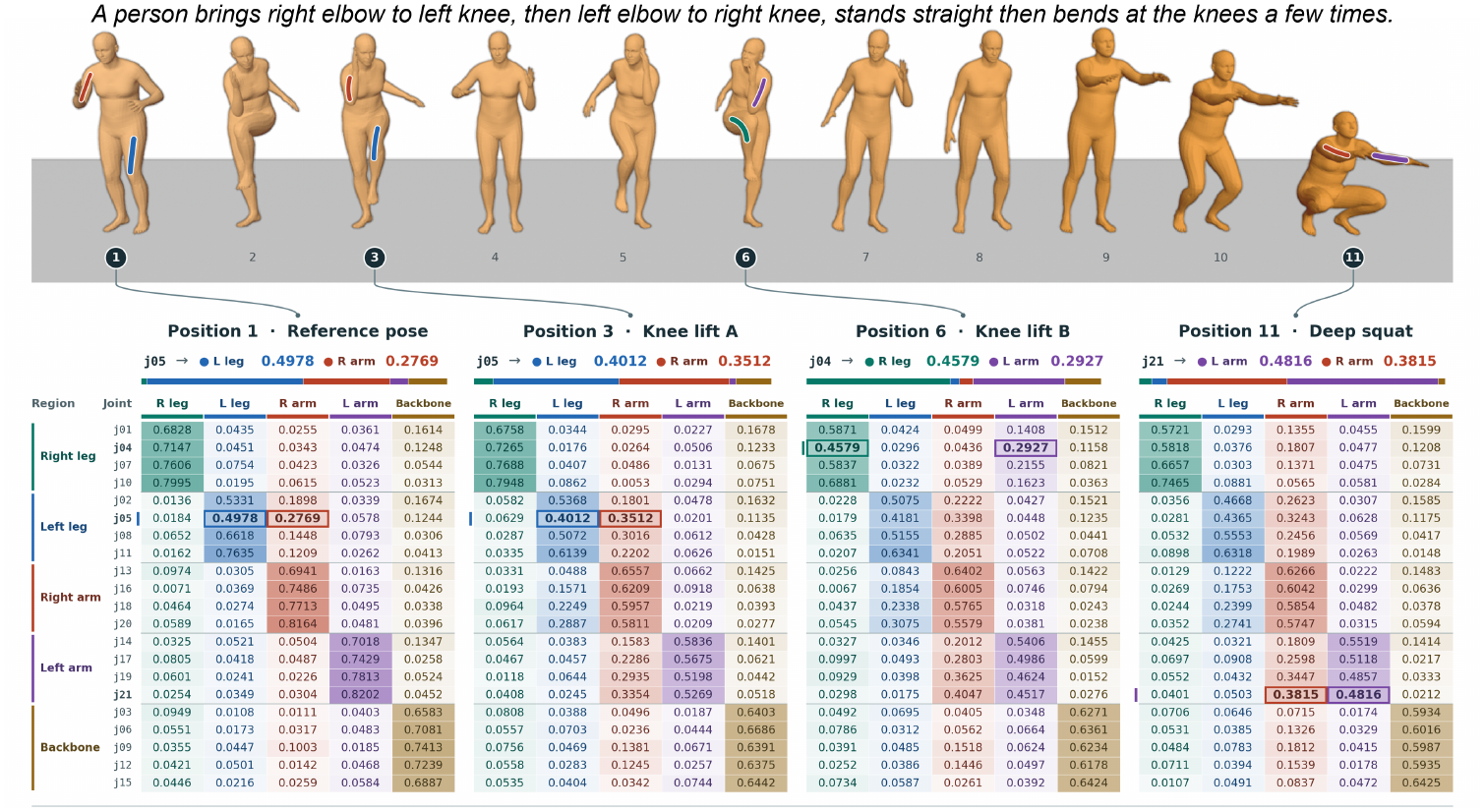}
  \caption{{\color{blue}\textbf{Joint-to-part assignments across motion phases.} The numbered poses follow alternating elbow-to-knee lifts and a deep squat. Each heatmap shows the assignment of individual joints (rows) to the five displayed part slots (columns) at one selected pose. The root slot is omitted. Colored outlines link the highlighted weights to the limbs in the corresponding pose.}}
  \label{fig:routing_motion_phases}
\end{figure}

{\color{blue}
\noindent\textbf{Joint-level routing during alternating knee lifts and a squat.}
Figure~\ref{fig:routing_motion_phases} follows a second motion sequence. Relative to the reference pose, the left knee (\texttt{j05}) assigns more weight to the right-arm slot during the first elbow-to-knee lift (0.2769 to 0.3512). During the opposite lift, the right knee (\texttt{j04}) increases its weight on the left-arm slot from 0.0474 to 0.2927. When both arms extend forward in the deep squat, the right-arm weight also increases along the left arm, from 0.0487 to 0.2598 at the shoulder (\texttt{j17}), from 0.0226 to 0.3447 at the elbow (\texttt{j19}), and from 0.0304 to 0.3815 at the wrist (\texttt{j21}). All three joints retain their largest weight on the left-arm slot.
\par}

\begin{figure}[!htb]
\centering
\includegraphics[width=0.7\linewidth,height=0.82\textheight,keepaspectratio]{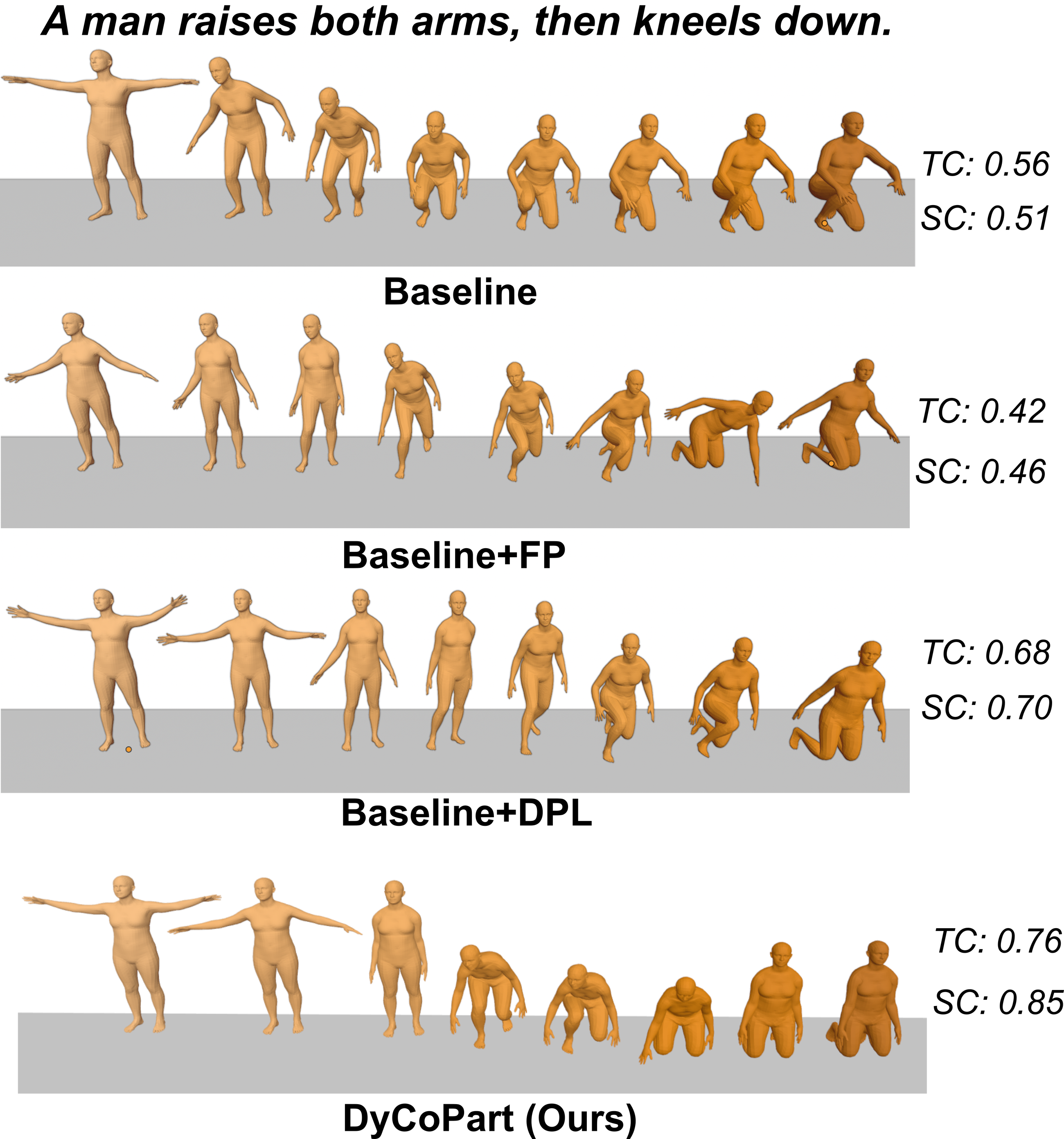}
\caption{\textcolor{blue}{Matched qualitative module comparison for ``A man raises both arms, then kneels down.'' Rows show the backbone, original FP, DPL, and Full model. All rows use the same prompt. The TC/SC values are example-specific and do not replace the dataset-level ablation results.}}
\label{fig:module_visualization}
\end{figure}

\begin{figure}[!htb]
\centering
\includegraphics[width=0.7\linewidth]{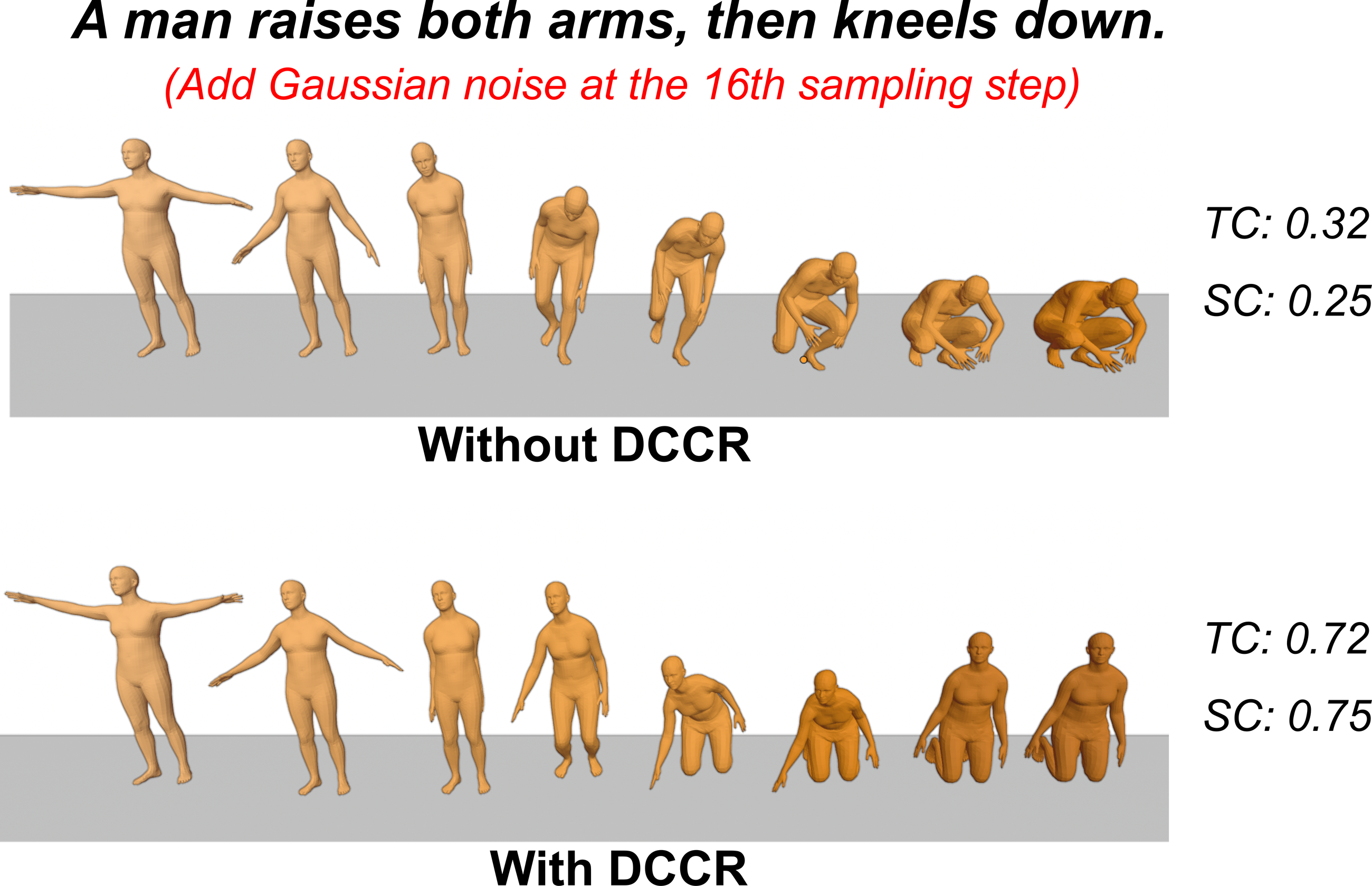}
\caption{\textcolor{blue}{Controlled qualitative comparison after Gaussian noise injection at the 16th sampling step, for the prompt ``A man raises both arms, then kneels down.'' Top: without DCCR; bottom: with DCCR. The TC/SC annotations describe this single example.}}
\label{fig:perturbation_recovery}
\end{figure}

{\color{blue}\subsection{Matched Routing and Temporal-Connection Controls}
\label{app:matched_routing_temporal}
\textbf{Routing.} The last four variants in Table~\ref{tab:routing_control} share the DPL joint encoder, aggregation framework, and downstream processing, including Part-SSM, with DCCR disabled. Matched hard routing uses anatomical one-hot assignments. Anatomical-prior-only static soft routing removes motion-conditioned logits and shares the learned prior assignments across samples and frames within each trained block. Sequence-conditioned, time-invariant soft routing averages routing logits over valid frames and shares the resulting assignments across that sequence. DPL predicts assignments per frame. Original FP and the backbone are architectural references.
}\begin{table}[H]
\centering\color{blue}\small
\caption{\textcolor{blue}{Routing controls on HumanML3D. The last four rows match feature processing. Best in bold; second-best underlined. -- denotes unavailable results.}}
\label{tab:routing_control}
\resizebox{0.75\linewidth}{!}{%
\begin{tabular}{lccccc}
\toprule
Model & R@3 $\uparrow$ & FID $\downarrow$ & KFID $\downarrow$ & TC $\uparrow$ & SC $\uparrow$ \\
\midrule
Baseline & 0.832 & 0.085 & 0.334 & \underline{0.603} & \underline{0.742} \\
Original FP & \underline{0.835} & \underline{0.069} & \underline{0.267} & 0.433 & 0.591 \\
Matched hard routing & 0.833 & 0.079 & 0.291 & 0.478 & 0.636 \\
\makecell[l]{Anatomical-prior-only\\static soft} & -- & 0.077 & -- & 0.531 & 0.681 \\
\makecell[l]{Sequence-conditioned\\time-invariant soft} & 0.834 & 0.076 & 0.281 & 0.520 & 0.669 \\
Dynamic soft routing (DPL) & \textbf{0.844} & \textbf{0.058} & \textbf{0.218} & \textbf{0.614} & \textbf{0.769} \\
\bottomrule
\end{tabular}}
\end{table}
{\color{blue}Both static soft controls improve coordination over matched hard routing. Dynamic routing achieves better FID, TC, and SC than both prior-only and sequence-conditioned static assignments under matched processing. These results support contributions from motion-conditioned assignments and their frame dependence beyond soft allocation alone.

\textbf{Temporal connections and message mechanism.} Current-frame targets receive sources from the previous frame, the same frame, or both adjacent frames. Within each message mechanism, the comparison changes temporal connections; DCCR retains its conditional biases and gates.
}\begin{table}[H]
\centering\color{blue}\small
\caption{\textcolor{blue}{Matched temporal-connection comparisons on HumanML3D. Best in bold; second-best underlined, including ties.}}
\label{tab:temporal_controls}
\resizebox{0.8\linewidth}{!}{%
\begin{tabular}{lccccc}
\toprule
Mechanism / sources & R@3 $\uparrow$ & FID $\downarrow$ & KFID $\downarrow$ & TC $\uparrow$ & SC $\uparrow$ \\
\midrule
DPL without coordination & 0.844 & 0.058 & 0.218 & 0.614 & 0.769 \\
Plain attention / previous & 0.843 & 0.061 & 0.224 & 0.612 & 0.767 \\
Plain attention / same & 0.842 & 0.064 & 0.230 & 0.609 & 0.764 \\
Plain attention / local bidirectional & 0.844 & 0.059 & 0.220 & 0.613 & 0.768 \\
DCCR / same & \underline{0.846} & 0.048 & 0.203 & 0.618 & 0.773 \\
DCCR / local bidirectional & \underline{0.846} & \underline{0.046} & \underline{0.201} & \underline{0.619} & \underline{0.774} \\
DCCR / previous (ours) & \textbf{0.848} & \textbf{0.041} & \textbf{0.191} & \textbf{0.623} & \textbf{0.777} \\
\bottomrule
\end{tabular}}
\end{table}
{\color{blue}Previous-frame DCCR achieves the best point estimates on all five metrics, reducing FID/KFID from 0.046/0.201 with local bidirectional sources to 0.041/0.191. Plain attention performs best with local bidirectional sources, but none of its tested variants improves the DPL reference. DCCR outperforms plain attention under each connection pattern. The results support the combined conditional-bias and gating design, and a benefit of previous-frame sources specifically within DCCR in offline generation. They do not establish temporal causality of the full denoiser. These comparisons report point estimates without independent-training-seed variance.

\textbf{Matched visualizations.} Figure~\ref{fig:module_visualization} compares the backbone, original FP, DPL, and Full model for the same prompt. In this example, DPL and Full better preserve the raised-arm-to-kneeling sequence; the Full model has the highest displayed TC/SC. The example complements the dataset-level controls and does not establish a universal ordering for every prompt.

}
{\color{blue}\subsection{Controlled Part Perturbations}
\label{app:controlled_perturbations}
We inject one perturbation at the Part-SSM output entering the final coordination block, at the 16th of 20 sampling steps. One balanced part slot per sample is perturbed over 20\% of valid motion frames. Masking sets features to zero; freezing repeats the preceding state; Gaussian noise has standard deviation 0.5 times the per-channel valid-feature standard deviation. Prompts, initial-noise seeds, slots, and windows are paired across settings, and the intervention is applied in both classifier-free guidance branches. DPL without DCCR is separately trained, so this comparison evaluates the complete DCCR design and its training objectives together.
}\begin{table}[H]
\centering\color{blue}\small
\caption{\textcolor{blue}{Inference perturbations: without / with DCCR. Each pair compares the separately trained DPL reference and Full model.}}
\label{tab:perturbation_recovery}
\resizebox{0.6\linewidth}{!}{%
\begin{tabular}{lccc}
\toprule
Perturbation & FID $\downarrow$ & TC $\uparrow$ & SC $\uparrow$ \\
\midrule
Clean & 0.058 / 0.041 & 0.614 / 0.623 & 0.769 / 0.777 \\
Mask & 0.094 / 0.051 & 0.568 / 0.610 & 0.736 / 0.763 \\
Freeze & 0.109 / 0.063 & 0.547 / 0.597 & 0.717 / 0.759 \\
Noise & 0.089 / 0.058 & 0.577 / 0.604 & 0.740 / 0.768 \\
\bottomrule
\end{tabular}}
\end{table}
{\color{blue}The model with DCCR obtains lower FID and higher TC/SC under all three perturbations, with smaller degradation from its own clean reference on each metric. Under Gaussian noise, FID is 0.058 versus 0.089 and TC/SC are 0.604/0.768 versus 0.577/0.740. Figure~\ref{fig:perturbation_recovery} illustrates the corresponding qualitative comparison: the model with DCCR follows the kneeling instruction more closely. The displayed TC/SC values are specific to that example, rather than the aggregate values in Table~\ref{tab:perturbation_recovery}. This evidence supports robustness to the tested feature corruptions, without independently isolating each training loss or proving a physical compensation mechanism.
}

{\color{blue}\subsection{Conditioning Reliability and Sensitivity}
\label{app:conditioning_diagnostics}
On 500 held-out HumanML3D motions, we evaluate three fixed noise realizations at each of three diffusion steps: 50 (SNR approximately 33.501), 150 (3.724), and 500 (0.08529). Clean contact labels are evaluation targets only. Contact-F1 is averaged over four channels; Event-F1 evaluates transitions before neighboring-frame expansion, using one-to-one matching with a tolerance of one frame. The final clean-motion prediction is a diagnostic reference and is not the intermediate signal consumed by DCCR.
}\begin{table}[H]
\centering\color{blue}\small
\caption{\textcolor{blue}{Contact reliability: Contact-F1 / Event-F1 (0--1). High, medium, and low noise correspond to steps 500, 150, and 50.}}
\label{tab:contact_reliability}
\resizebox{0.75\linewidth}{!}{%
\begin{tabular}{lccc}
\toprule
Signal & High noise & Medium noise & Low noise \\
\midrule
Raw noisy contact channels & 0.492 / 0.164 & 0.678 / 0.402 & 0.928 / 0.802 \\
Intermediate proxy used by DCCR & 0.548 / 0.236 & 0.824 / 0.665 & 0.953 / 0.876 \\
Final predicted $\hat x_0$ & 0.576 / 0.268 & 0.859 / 0.718 & 0.967 / 0.912 \\
\bottomrule
\end{tabular}}
\end{table}
{\color{blue}The intermediate proxy improves both F1 scores over raw noisy channels at every evaluated noise level, but remains imperfect at high noise (Contact-F1 0.548; Event-F1 0.236). Its usefulness for generation is therefore assessed separately by paired inference interventions.

All conditioning interventions use the same trained Full checkpoint, initial-noise seeds, sampling settings, evaluation cohort, and evaluators. Disabling phase conditioning removes its edge-scoring and gating contributions. Disabling event enhancement sets $\eta\epsilon_t=0$ while preserving ordinary gated messages. Disabling $\mathbf c_t$ removes only its DCCR conditioning terms; the whole-body pathway and fusion remain active. The high-noise intervention disables phase/event contributions at every denoiser evaluation with schedule SNR below 1: training steps 260--1000 (one-based), or indices 259--999 (zero-based), for the 1000-step linear beta schedule. For UniPC, the actual noise level of each evaluation determines the intervention. The diagnostic point at step 500 does not define this boundary. DPL without DCCR is a separately trained reference.
}\begin{table}[H]
\centering\color{blue}\small
\caption{\textcolor{blue}{Conditioning sensitivity. Best in bold; second-best underlined. The first two rows reproduce the original reference results.}}
\label{tab:conditioning_sensitivity}
\resizebox{0.7\linewidth}{!}{%
\begin{tabular}{lcccc}
\toprule
Setting & FID $\downarrow$ & TC $\uparrow$ & SC $\uparrow$ & Skate (\%) $\downarrow$ \\
\midrule
DPL without DCCR (reference) & 0.058 & 0.614 & 0.769 & 3.691 \\
Full (reference) & \textbf{0.041} & \textbf{0.623} & \textbf{0.777} & \textbf{2.657} \\
No event enhancement, all steps & \underline{0.045} & \underline{0.620} & \underline{0.775} & \underline{2.948} \\
No phase/event, all steps & 0.053 & 0.615 & 0.770 & 3.386 \\
No phase/event, SNR $<1$ only & 0.047 & 0.619 & 0.774 & 3.006 \\
No $\mathbf c_t$ terms in DCCR, all steps & 0.050 & 0.617 & 0.772 & 3.164 \\
\bottomrule
\end{tabular}}
\end{table}
{\color{blue}Removing phase/event conditioning throughout sampling increases FID from 0.041 to 0.053 and Skate from 2.657\% to 3.386\%. Disabling it only when SNR is below 1 still worsens FID to 0.047 and Skate to 3.006\%, so the high-noise contributions are useful despite imperfect physical-contact accuracy. Removing event enhancement or whole-body conditioning also worsens the reported metrics. These checkpoint interventions establish sensitivity to the learned conditions, not the accuracy of a physical phase estimator or the performance of retrained ablations.
}

{\color{blue}\subsection{Coordination-Focused Human Evaluation}
\label{app:human_coordination}
We conducted a blinded pairwise study on 60 randomly selected HumanML3D test prompts, fixed before inspecting outputs. DyCoPart was compared with the internal backbone, SALAD, and ParCo. One output per prompt and method was selected by a predefined sampling rule without output screening. Rendering and playback settings were identical, method identities were hidden, and presentation order and left/right placement were randomized. From a pool of 10 raters, five distinct raters assessed each prompt--comparison pair, yielding 300 judgments per comparison and 900 overall. Raters selected the motion with more natural coordination among the arms, legs, and torso, with ties allowed.
}
\begin{table}[H]
\centering\color{blue}\small
\caption{\textcolor{blue}{Coordination preferences. Tie-adjusted preference assigns half a vote to each tie; each comparison contains 300 judgments.}}
\label{tab:human_coordination}
\resizebox{0.9\linewidth}{!}{%
\begin{tabular}{lcccc}
\toprule
Comparator & DyCoPart wins & Ties & Comparator wins & Tie-adjusted preference \\
\midrule
Internal backbone & 181 & 44 & 75 & 67.7\% \\
SALAD & 168 & 37 & 95 & 62.2\% \\
ParCo & 217 & 24 & 59 & 76.3\% \\
\bottomrule
\end{tabular}}
\end{table}
{\color{blue}DyCoPart received higher coordination preference than every comparator on the evaluated prompts, providing perceptual evidence alongside the automatic coordination metrics.}

\section{Implementation Details}
\label{app:Implementation_Details}
We implemented DyCoPart with a frozen CLIP text encoder with condition dropout probability 0.1. The diffusion process follows DDPM~\cite{ho2020denoising} with 1000 training steps, a linear beta schedule from 1e-4 to 0.02. During inference, we adopt the UniPC~\cite{zhao2023unipc} multistep sampler with solver order 2 and 20 denoising steps, together with classifier free guidance using a guidance scale of 5. The model is optimized by AdamW~\cite{loshchilov2017decoupled} with a learning rate of 1e-4, batch size 128. We train the model for 300 epochs on HumanML3D and 1000 epochs on KIT using two NVIDIA RTX 4090 GPUs, with an average training time of about 11 hours. The final model contains 17.6M parameters and average inference time is 121 ms.

\subsection{Datasets}
\label{app:dataset_statistics}
We evaluate our method on two widely used text-to-motion benchmarks, \textbf{HumanML3D}~\cite{guo2022generating} and \textbf{KIT-ML}~\cite{plappert2016kit}. HumanML3D contains 14,616 motion clips and 44,970 textual descriptions, covering diverse daily actions, sports, and locomotion patterns. KIT-ML includes 3,911 motion sequences and 6,278 language annotations collected from multiple motion capture sources.

\subsection{Routing Notation and Anatomical Anchoring}
\label{app:routing_details}
The six semantic slots used in Dynamic Part Learning and the six nodes of DCCR refer to the same set of body regions, so the slot counts denoted by $P$ and $S$ in the main text satisfy $P=S=6$. The anatomical distance is the minimum shortest-path distance from joint $j$ to the anchor set $\mathcal{A}_p$ on the kinematic graph:
\begin{equation}
d_{\mathcal{G}}(j,\mathcal{A}_p)
=\min_{a\in\mathcal{A}_p}\operatorname{dist}_{\mathcal{G}}(j,a).
\label{eq:app_anchor_distance}
\end{equation}
The GNN adjacency and anatomical routing prior serve complementary roles. The adjacency supplies a kinematic-connectivity prior for propagating joint information along skeletal edges. The routing prior anchors each slot to a coarse semantic region, such as an arm or a leg. Skeletal connectivity therefore informs the learned features, while the anchor sets fix the semantic meaning of the slots. The final routing weights combine these features with the slot prior and vary with the motion state.

The token notation tracks three stages: $\mathbf{z}_{t,p}$ denotes the aggregated joint features in Dynamic Part Learning, $\tilde{\mathbf{z}}_{t,p}$ denotes their Part-SSM-enhanced representation, and $\mathbf{z}^{\mathrm{vg}}_{t,p}$ denotes the DCCR-rectified token. The DCCR subsection locally abbreviates its Part-SSM-enhanced input as $\mathbf{z}_{t,s}$; its historical source $\bar{\mathbf{z}}_{t,s}$ is this enhanced token shifted to the previous frame. Similarly, $e_{t,j,p}$ is a joint-to-slot routing logit, whereas $e_{t,s,r}$ is a directed slot-to-slot compatibility logit. Their indices identify the distinct operations.

The whole-body condition $\mathbf{c}_t$ supplies context from the whole-motion branch, and the phase feature $\mathbf{p}_t$ encodes the root state and foot-contact features. The maps $\Psi_c$ and $\Psi_p$ convert these conditions into $P\times P$ edge-modulation matrices; the gate projections modulate the target update. These contextual signals complement the part tokens used by DCCR and the active intervention losses detailed in Appendix~\ref{app:coord_reg}.

{\color{blue}For clarity, $A_{t,s,r}$ and $g_{t,r}$ represent two distinct levels of coordination control: the former specifies the relative contribution of source part $s$ to target part $r$, whereas the latter controls the overall message injection strength for target part $r$. The event indicator $\epsilon_t$ provides an additional modulation of the injected message. The three perturbation types have distinct meanings: masking removes selected part information, freezing holds selected part representations temporally unchanged, and noise injection adds perturbations to selected part features. All are applied exclusively during training.}

\subsection{Baseline Architecture and Experimental Controls}
\label{app:baseline_details}
The baseline in Appendix~\ref{app:joint_ablation} is a text-conditioned diffusion denoiser with two stacked Spatial--Temporal Mamba blocks. Spatial Mamba models inter-joint dependencies within each frame, and Temporal Mamba models motion evolution across frames. It shares the full model's text encoder, diffusion objective, training protocol, sampler, and guidance setting. It excludes FP, DPL, Part-SSM, DCCR, part perturbations, and intervention losses. {\color{blue}The part pathway runs alongside the retained whole-body pathway and is fused back into it. Original FP concatenates joints within fixed anatomical groups and uses part-specific projections without a skeleton GNN. DPL uses the two-layer skeleton GNN and weighted aggregation. Thus, original FP is not a one-hot substitution inside the full DPL encoder. Table~\ref{tab:routing_control} supplies that matched hard-routing control and a time-invariant soft control, with the DPL joint encoder, aggregation framework, and downstream Part-SSM held fixed and DCCR disabled.} The separate MDM experiment uses the common 15-step sampling protocol specified in Appendix~\ref{app:mdm_transfer}.

\subsection{Computational Overhead}
\label{app:computational_overhead}
Table~\ref{tab:app_overhead} separates model parameters, denoiser computation, inference latency, and training cost for the same-backbone variants. The full model adds 0.41M parameters (2.4\%), 5.94\% GFLOPs, and 5.9\% inference latency over the baseline. Training wall-clock time increases from 9.44 to 11.00 hours on two RTX 4090 GPUs, corresponding to 18.88 and 22.00 GPU-hours, respectively.

\begin{table}[H]
\centering
\small
\caption{Computational overhead of fixed and learned part designs. GFLOPs are per denoiser evaluation; inference latency and total training cost are separate measurements. Training uses two RTX 4090 GPUs.}
\label{tab:app_overhead}
\resizebox{0.9\linewidth}{!}{%
\begin{tabular}{lccccc}
\toprule
Variant & Params (M) & GFLOPs / denoiser & Inference (ms) & Training (h) & GPU-hours \\
\midrule
Baseline & 17.22 & 11.818 & 114.3 & 9.44 & 18.88 \\
\quad + FP & 17.25 & 11.928 & 116.5 & 9.50 & 19.00 \\
\quad + DPL & 17.34 & 12.216 & 118.1 & 9.76 & 19.52 \\
\quad + FP + DCCR & 17.50 & 12.122 & 117.9 & 10.65 & 21.30 \\
DyCoPart (Full) & 17.63 & 12.520 & 121.0 & 11.00 & 22.00 \\
\bottomrule
\end{tabular}}
\end{table}

For fixed feature widths, the additional joint-to-slot routing and cross-part coordination operations scale as $O(TJP)$ and $O(TP^2)$, respectively, where $T$ is sequence length, $J$ is joint count, and $P$ is the number of part slots. With $P=6$ and a fixed skeleton, these operations scale linearly with sequence length. The six coarse anatomical slots are shared across motions; motion-dependent routing and directed dependencies are learned without action-specific manual rules. The measured overhead and MDM transfer support practical integration across the evaluated backbones. Depth scaling is assessed separately in Appendix~\ref{app:matched_depth}.

\section{Limitations and Future Work}
\label{app:Limitations_and_Future_Work}
Although DyCoPart achieves strong performance in text to motion generation, it still has two limitations. First, our experiments are conducted on HumanML3D and KIT-ML, which are widely used benchmarks but mainly focus on short single-person motions. As a result, the current results do not fully demonstrate the generalization ability of DyCoPart in more complex scenarios, such as long-horizon motion generation, human-object interaction, scene-constrained motion, and multi-person coordination. Future work will extend dynamic body-part coordination to these challenging settings, where generated motions need to satisfy richer semantic, spatial, and physical constraints.

The matched-depth results in Appendix~\ref{app:matched_depth} further bound the current evaluation: two layers is the best observed setting under a shared training configuration, rather than a universally optimized depth. Depth-specific learning rates, schedules, and training budgets were not explored. The present evidence does not establish the cause of the degradation beyond two layers or improved depth scalability.

Second, DyCoPart learns motion adaptive body parts from six coarse semantic part slots under anatomical prior guidance. This design provides greater flexibility than fixed part partitions, but the number and semantic granularity of part slots are still manually specified. Such a formulation may be suboptimal for actions that require finer hand, foot, head, or torso control, or for motions whose coordination structures vary significantly across action types. In future work, we will explore hierarchical and data-driven part discovery, enabling the model to adaptively determine the number, scale, and organization of body parts according to the input motion and text.

The anatomical anchors also depend on the skeleton definition. Applying the model to a substantially different skeleton may require remapping these anchors, even though the learned routing remains motion-dependent.

\end{document}